\documentclass{article}

\usepackage{microtype}
\usepackage{graphicx}
\usepackage{subcaption}
\usepackage{booktabs}
\usepackage{hyperref}

\usepackage[preprint]{icml2027}

\usepackage{amsmath}
\usepackage{amssymb}
\usepackage{mathtools}
\usepackage{amsthm}
\usepackage{tikz}
\usetikzlibrary{arrows.meta,positioning,fit,calc,shapes.geometric}
\usepackage[capitalize,noabbrev]{cleveref}

\theoremstyle{plain}
\newtheorem{theorem}{Theorem}[section]
\newtheorem{proposition}[theorem]{Proposition}

\theoremstyle{definition}

\theoremstyle{remark}

\theoremstyle{definition}

\newcommand{\E}{\mathbb{E}}
\newcommand{\KL}{\mathrm{KL}}

\icmltitlerunning{HIVE: Probabilistic Graph-Valued Memory for Multi-Agent Language Models}

\begin{document}

\twocolumn[
\icmltitle{HIVE: Graph-Valued Probabilistic Latent Memory\\
for Cooperative Multi-Agent Language Models}

\begin{icmlauthorlist}
\icmlauthor{Omer Haq}{anon}
\end{icmlauthorlist}

\icmlaffiliation{anon}{Independent Researcher}
\icmlcorrespondingauthor{Omer Haq}{haqomer1@gmail.com}

\icmlkeywords{multi-agent systems, graph-valued latent states, sequential Monte Carlo, language model adaptation, cooperative decision-making, Dec-POMDP}

\vskip 0.3in
]

\printAffiliationsAndNotice{}

\begin{abstract}
Beyond scaling individual model capacity, we investigate scaling intelligence through learned organization, coordination, and collective adaptation. Multi-agent language model systems typically communicate by decoding internal representations into language and re-encoding the resulting messages. We hypothesize that a learned latent communication medium can improve this information--computation trade-off by integrating distributed evidence in a persistent representation and directly modulating agent computation. We introduce HIVE (Hierarchical Intelligence via Emergence), an architecture for collectively adaptive language models in which a persistent probabilistic latent graph assimilates distributed experience and generates distinct SALM-style adaptations of individual observation and policy networks. The graph decouples the number of latent nodes from the number of agents and permits heterogeneous backbones, directed communication and shared uncertainty. We derive the unrestricted joint law and its independent first-order, fixed-connectivity and deterministic specializations, and develop Bayesian filtering, sequential importance sampling, variational learning and joint policy optimization. Shared graph uncertainty can induce action dependence even under conditionally independent policies. HIVE provides a framework for studying distributed memory, latent communication and collective adaptation. This is an architectural and mathematical preprint; empirical evaluation is ongoing.
\end{abstract}

\section{Introduction}
\label{sec:intro}
Much of the progress in language models has been driven by scaling individual model capacity, data, and training compute. We investigate a complementary scaling axis: the organization of interacting models, their coordination, distributed memory, and collective computational adaptation. Our hypothesis is that collective capabilities can grow not only by making individual models larger, but also by learning how models communicate, accumulate knowledge and modulate one another. Cooperative agents often possess complementary evidence about an environment. A central problem is not merely how to exchange this evidence, but how to retain it, integrate uncertainty about it, and use it to change subsequent computation and decisions. Multi-agent language model (LLM) systems typically communicate through text~\citep{li2023camel,wu2024autogen,hong2024metagpt,park2023generative}. A sending model transforms internal continuous representations into discrete tokens; a receiving model encodes those tokens back into continuous representations. Across repeated interactions this creates successive representation bottlenecks and requires decoding and re-encoding. Language is an effective interface for human communication, but need not be the most efficient representation for communication between learned computational systems.

We hypothesize that a collective can learn a persistent latent communication medium optimized for its joint predictive and decision-making objectives. Rather than requiring each agent to verbalize its knowledge, a graph of latent states can integrate complementary evidence and propagate representations directly. This is not a claim that continuous communication is intrinsically superior: finite precision, graph bandwidth, memory capacity, inference cost, and learned compression all constrain it. The hypothesis is that task-optimized latent communication can improve the information--computation trade-off relative to language-mediated alternatives at matched budgets.

We introduce HIVE (Hierarchical Intelligence via Emergence), an architecture for collectively adaptive neural computation building on Recursive State-Augmented Language Models (Recursive SALM; \citealp{haq2026salm}). In SALM, a persistent latent state generates adaptations of a pretrained predictor and is recursively updated by experience. HIVE extends this mechanism to collectively adaptive neural computation: a persistent shared graph assimilates distributed observations, actions, and optionally rewards, and generates adaptations of multiple predictors. Individual observation models and policies are SALM-style predictors: distinct graph-to-adaptation networks can dynamically modulate distinct pretrained backbones. Consequently, a worker's observation can change another agent's effective computation, not merely the text presented to it. A stochastic graph belief additionally represents alternative collective hypotheses, enabling evidence fusion and correlated decisions under shared uncertainty.

Even with a fixed admissible graph, functional organization can be learned: the interaction encoders, edge-wise communication strengths, persistent representations, and agent-specific adaptations are optimized rather than prescribed. We do not assume that a hierarchy or specialized roles necessarily emerge. The architecture distinguishes the number of agents from the number of graph nodes, permits heterogeneous backbones and directed communication, and supports non-hierarchical as well as hierarchical organizations. A large model might coordinate smaller models through latent adaptations; whether such organization improves specialization, collective inference, or compute efficiency is an open empirical question. Explicit language communication remains compatible with HIVE.

\paragraph{Contributions.} (i) We formulate a general controlled graph-valued latent model and derive independent specializations of its dynamics, emissions, policies and rewards. (ii) We specify a modular architecture linking agent-side contextual encoding, graph dynamics, and separate graph-conditioned adaptations of observation and policy LLMs. (iii) We derive Bayesian filtering, sequential importance sampling, variational learning, imitation and cooperative policy optimization for the controlled graph model; we distinguish shared latent uncertainty from explicit same-round action dependence and identify two routes for cross-agent influence. (iv) We report preliminary component diagnostics, including in-sample pretrained-LLM transfer and finite-state learning tests. These motivate ongoing experiments, not a claim of generalization or superior communication efficiency.

\section{Probabilistic Formulation}
\label{sec:formulation}
Let $N$ agents interact for $T$ events, with joint observation $X_t=(x_t^1,\ldots,x_t^N)$, joint action $A_t=(a_t^1,\ldots,a_t^N)$, and reward vector $R_t=(r_t^0,r_t^1,\ldots,r_t^N)$, where $r_t^0$ denotes collective reward. Let $G_t=(W_t,Z_t)$ be the latent graph, $Z_t=(z_{1,t},\ldots,z_{M,t})$, $z_{n,t}\in\mathbb R^{d_n}$, and $W_t\in\mathbb R^{M\times M}$ a directed adjacency matrix, with $W_{t,uv}$ representing the edge from $u$ to $v$. The principal architecture uses binary adjacency with learned edge-wise communication strengths; weighted adjacency is also admissible. The number of nodes $M$ need not equal $N$. Define observed history $H_t=(X_{<t},A_{<t},R_{<t})$. An event is a joint interaction rather than a token; observations or actions can be empty when appropriate. Appendix~\ref{app:notation} summarizes notation.

\subsection{Unrestricted joint law}
The within-event order is $G_t,X_t,A_t,R_t,G_{t+1}$. This allows reward feedback to condition the next graph. Applying the chain rule without independence assumptions gives
\begin{align}
&p(X_{1:T},A_{1:T},R_{1:T},G_{1:T+1})\nonumber\\
&=p(G_1)\prod_{t=1}^T p(X_t\mid G_{1:t},H_t)\nonumber\\
&\quad\times\Pi(A_t\mid G_{1:t},H_t,X_t)\nonumber\\
&\quad\times p(R_t\mid G_{1:t},H_t,X_t,A_t)\nonumber\\
&\quad\times p(G_{t+1}\mid G_{1:t},H_{t+1}).\label{eq:joint}
\end{align}
This ordering is a choice of factorization, not a claim that only adjacent variables are dependent. Reward-after-transition is equivalent at the unrestricted level by the chain rule; restrictions on the factors can produce different models (Appendix~\ref{app:joint}). The graph-conditioned action factor permits observational inference when actions carry latent information. For controlled interaction we separately specify the deployed action mechanism using only available information; this is a restriction of the unrestricted joint law, not a consequence of marginalization (Section~\ref{sec:inference}).

\subsection{First-order and graph-sufficient specializations}
Removing previous latent graphs from the emission and policy yields $p(X_t\mid G_t,H_t)$ and $\Pi(A_t\mid G_t,H_t,X_t)$. History can still enter directly through visible context. Independently we can impose graph sufficiency for the emission, $p(X_t\mid G_t)$, and for the policy, $\Pi(A_t\mid G_t,X_t)$, or further $\Pi(A_t\mid G_t)$. The first-order transition is $p(G_{t+1}\mid G_t,X_t,A_t,R_t)$; the local reward law is $p(R_t\mid G_t,X_t,A_t)$, optionally reduced to $p(R_t\mid G_t,A_t)$ or $p(R_t\mid G_t)$. The graph-sufficient, reward-conditioned model is
\begin{align}
&p(X_{1:T},A_{1:T},R_{1:T},G_{1:T+1})\nonumber\\
&=p(G_1)\prod_{t=1}^T p(X_t\mid G_t)\Pi(A_t\mid G_t,X_t)\nonumber\\
&\quad\times p(R_t\mid G_t,X_t,A_t)\nonumber\\
&\quad\times p(G_{t+1}\mid G_t,X_t,A_t,R_t).\label{eq:first}
\end{align}
These are separate assumptions, not consequences of the chain rule. A first-order recurrence need not be autonomous.

\begin{table}[t]
\centering\small
\caption{Transition regimes. ``Passive'' denotes no direct action input. Each row is a restriction of the general first-order kernel.}
\label{tab:regimes}
\begin{tabular}{@{}ll@{}}\toprule
Regime & Transition kernel \\\midrule
Passive autonomous & $p(G_{t+1}\mid G_t)$\\
Passive recursive & $p(G_{t+1}\mid G_t,X_t)$\\
Action-conditioned & $p(G_{t+1}\mid G_t,A_t)$\\
Active recursive & $p(G_{t+1}\mid G_t,X_t,A_t)$\\
Reward-conditioned & $p(G_{t+1}\mid G_t,X_t,A_t,R_t)$\\\bottomrule
\end{tabular}
\end{table}

\subsection{Connectivity and node dynamics}
The unrestricted graph transition decomposes exactly as
\begin{align}
&p(G_{t+1}\mid G_{1:t},H_{t+1})\nonumber\\
&=p(W_{t+1}\mid W_{1:t},Z_{1:t},H_{t+1})\nonumber\\
&\quad\times p(Z_{t+1}\mid W_{1:t+1},Z_{1:t},H_{t+1}).\label{eq:graphdec}
\end{align}
For known fixed connectivity $W_t=W$, the first factor is a point mass $\delta_W$. Leaving $W$ implicit, the state is simply $Z_t$, and the general first-order node kernel is $p(Z_{t+1}\mid Z_t,X_t,A_t,R_t)$. The other regimes in Table~\ref{tab:regimes} follow by dropping conditioning variables. Time-invariant but unknown $W\sim p(W)$ is a static-parameter inference problem; time-varying $W_t$ permits evolving communication structure. We focus on known static graphs and leave inference over connectivity and dynamic graph organization for future research. For $N=M=1$ with fixed connectivity, the formulation is a single-agent controlled latent-state model; HIVE extends this limit through structured latent communication and distinct graph-generated adaptations of multiple predictive and decision-making networks.

\section{HIVE Architecture}
\label{sec:routing}
Appendix~\ref{app:networks} summarizes the networks, their roles, and their parameter-sharing choices.
\subsection{Joint observation and action families}
For a chosen agent order the chain rule gives
\begin{align}
p(X_t\mid G_t,H_t)&=\prod_i p_i(x_t^i\mid G_t,H_t,x_t^{<i}),\\
\Pi(A_t\mid G_t,H_t,X_t)&=\prod_i\pi_i(a_t^i\mid G_t,H_t,X_t,a_t^{<i}).
\end{align}
Here $x_t^{<i}=(x_t^1,\ldots,x_t^{i-1})$ and likewise for $a_t^{<i}$. Conditional independence removes the preceding agents' variables from each factor. The observation model can additionally omit $H_t$; the policy can omit $H_t$, restrict $X_t$ to $x_t^i$, or omit $X_t$ entirely. These restrictions on information access are distinct from independence across agents. Autoregressive policies permit same-round dependence; independent policies permit parallel action generation conditional on a shared graph.

\subsection{Agent-to-graph encoding and graph dynamics}
Each agent has an interaction encoder $E_i$ for the completed event:
\begin{equation}
 h_t^i=E_i(x_t^i,a_t^i,r_t^i,r_t^0),\qquad h_t=(h_t^1,\ldots,h_t^N).
\end{equation}
The reward inputs are optional. An encoder may be trained from scratch, fine-tuned from a pretrained encoder such as BERT, or use frozen LLM representations as in SALM. In the latter case a trainable encoder may operate on contextual token embeddings $\mathsf H_{i,t}^{\mathrm{obs}},\mathsf H_{i,t}^{\mathrm{act}}$; these are distinct from the history $H_t$. Separate encoders for the different modalities are also possible.

\paragraph{Graph transition.} The first-order kernel $p_\theta(G_{t+1}\mid G_t,X_t,A_t,R_t)$ separates connectivity and node evolution as in Section~\ref{sec:formulation}. For known fixed connectivity, the kernel is $p_\theta(Z_{t+1}\mid Z_t,X_t,A_t,R_t)$, with $W$ implicit. Let $W$ be a binary directed adjacency matrix and define the incoming neighborhood $\mathcal N_W(n)=\{m:W_{mn}=1\}$. A graph network of computation depth $L$ first assimilates encoded interactions into node representations,
\begin{equation}
 z_{n,t}^{(0)}=F_{\mathrm{in},n}(z_{n,t},h_t),\label{eq:graphinput}
\end{equation}
and then performs $L$ synchronous computation layers:
\begin{equation}
\begin{split}
 z_{n,t}^{(\ell+1)}=F_n^{(\ell)}\big(&z_{n,t}^{(\ell)},\\[-2pt]
 &\{z_{m,t}^{(\ell)}\}_{m\in\mathcal N_W(n)}\big),
\end{split}
\label{eq:graphlayer}
\end{equation}
for $\ell=0,\ldots,L-1$. The input network can learn which agent encodings are relevant to each node. Both input assimilation and message passing are internal computations of a single event transition, not additional temporal transitions. No particular aggregation, recurrent cell or pooling is required. A distribution head $F_{\mathrm{out}}$ applied to $Z_t^{(L)}=(z_{1,t}^{(L)},\ldots,z_{M,t}^{(L)})$ parameterizes the node transition; in the deterministic case $Z_{t+1}=F_{\mathrm{out}}(Z_t^{(L)})$. One temporal update thus comprises $L$ graph computation layers, independently of the event horizon $T$.

\paragraph{Connectivity and learned communication.} Binary edges specify admissible node-to-node pathways, not their strength. A graph attention layer can learn state-dependent relative strengths, or independent sigmoid gates can modulate individual edges even at in-degree one; explicitly weighted message passing is another realization~\citep{gilmer2017mpnn,battaglia2018relational}. The general probabilistic model also permits weighted or evolving adjacency. Agent-to-node input access and node-to-agent adaptation access are separate from graph adjacency. In a route-local specialization, each node receives only encodings from its associated agent or agents; one agent may be associated with several nodes, and several agents may share a node. These associations need not be one-to-one or fixed in the unrestricted architecture. With global access to $h_t$, evidence can reach a node directly, without traversing edges; graph disconnection then isolates only node-to-node propagation, not all information exchange. Appendix~\ref{app:architecture} provides concrete realizations and the conditions for structural isolation.

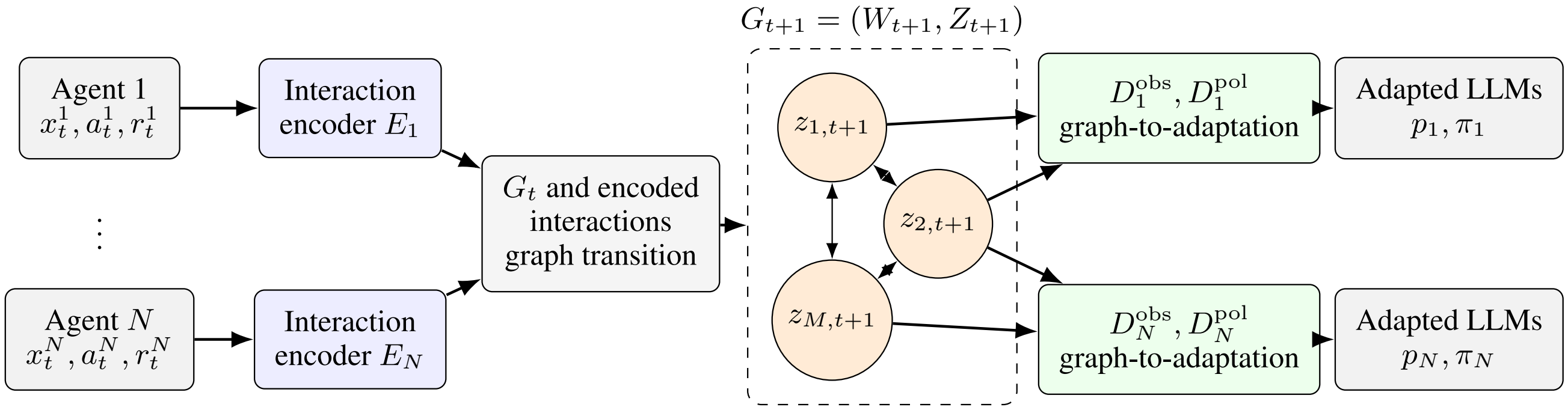
\begin{figure*}[t]
\centering
\resizebox{\textwidth}{!}{\begin{tikzpicture}[font=\small,>=Latex,box/.style={draw,rounded corners=3pt,align=center,inner sep=6pt,minimum height=0.85cm},arr/.style={->,thick},nd/.style={circle,draw,fill=orange!16,minimum size=0.8cm}]
\node[box,fill=gray!10] (a1) at (0,1.2) {Agent 1\\$x_t^1,a_t^1,r_t^1$};
\node[box,fill=gray!10] (an) at (0,-1.2) {Agent $N$\\$x_t^N,a_t^N,r_t^N$};
\node at (0,0) {$\vdots$};
\node[box,fill=blue!7] (e1) at (2.6,1.2) {Interaction\\encoder $E_1$};
\node[box,fill=blue!7] (en) at (2.6,-1.2) {Interaction\\encoder $E_N$};
\node[box,fill=gray!8] (g) at (5.2,0) {$G_t$ and encoded\\interactions\\graph transition};
\node[nd] (n1) at (7.6,1.0) {$z_{1,t+1}$};
\node[nd] (n2) at (8.7,0) {$z_{2,t+1}$};
\node[nd] (nm) at (7.6,-1.0) {$z_{M,t+1}$};
\draw[<->] (n1)--(n2);\draw[<->] (n2)--(nm);\draw[<->] (n1)--(nm);
\node[draw,dashed,rounded corners,fit=(n1)(n2)(nm),inner sep=7pt,label=above:{$G_{t+1}=(W_{t+1},Z_{t+1})$}] (graph) {};
\node[box,fill=green!7] (d1) at (11.2,1.2) {$D_1^{\mathrm{obs}},D_1^{\mathrm{pol}}$\\graph-to-adaptation};
\node[box,fill=green!7] (dn) at (11.2,-1.2) {$D_N^{\mathrm{obs}},D_N^{\mathrm{pol}}$\\graph-to-adaptation};
\node[box,fill=gray!10] (p1) at (14,1.2) {Adapted LLMs\\$p_1,\pi_1$};
\node[box,fill=gray!10] (pn) at (14,-1.2) {Adapted LLMs\\$p_N,\pi_N$};
\draw[arr] (a1)--(e1);\draw[arr] (an)--(en);\draw[arr] (e1)--(g);\draw[arr] (en)--(g);\draw[arr] (g)--(graph);\draw[arr] (n1)--(d1);\draw[arr] (n2)--(d1);\draw[arr] (n2)--(dn);\draw[arr] (nm)--(dn);\draw[arr] (d1)--(p1);\draw[arr] (dn)--(pn);
\end{tikzpicture}}
\caption{Information assimilation and computational adaptation. Encodings of completed interactions are routed to graph nodes, whose recurrent dynamics integrate information. Separate graph-to-adaptation networks $D_i^{\mathrm{obs}},D_i^{\mathrm{pol}}$ then generate the adaptations that modulate each agent's observation and policy backbones for event $t+1$. Edges and routes are illustrative; agent and node counts are independent. Reward conditioning is optional; the collective reward may also enter each encoder. In stochastic HIVE this pathway acts on graph particles; likelihood reweighting provides an additional information channel.}
\label{fig:hive_arch}
\end{figure*}

\paragraph{Why a graph?} A monolithic latent vector can in principle represent the same information. Graph structure instead exposes the organization of collective computation: sparse directed interactions, modular memory, and distinct readout and input routes for heterogeneous backbones. It provides an inductive bias for learning local and hierarchical communication and a means of intervening on specific pathways. Centralized Bayesian reweighting is a separate, potentially global channel, not eliminated by edge sparsity. These advantages are architectural hypotheses; dimension-, parameter- and compute-matched centralized-vector controls are needed to establish their empirical value.

\subsection{Graph-to-agent adaptation}
Each agent has a SALM-style observation predictor and policy predictor. Unlike a graph readout that merely supplies additional features to a fixed predictor, the SALM write mechanism generates a state-dependent change to the backbone's computation. Define separate graph-to-adaptation networks
\begin{align}
\alpha_{i,t}^{\mathrm{obs}}&=D_i^{\mathrm{obs}}(G_t),&
\alpha_{i,t}^{\mathrm{pol}}&=D_i^{\mathrm{pol}}(G_t).
\end{align}
Each $D_i$ may use all graph nodes or a restricted subset (a readout route), and can generate different adaptations at different sites of the corresponding LLM. For example, with local observation and independent actions,
\begin{align}
p_i(x_t^i\mid G_t)&=p_{\theta_{0,i}^{\mathrm{obs}}}(x_t^i;\alpha_{i,t}^{\mathrm{obs}}),\\
\pi_i(a_t^i\mid G_t,x_t^i)&=p_{\theta_{0,i}^{\mathrm{pol}}}(a_t^i\mid x_t^i;\alpha_{i,t}^{\mathrm{pol}}).
\end{align}
The notation after the semicolon denotes a generated adaptation of the frozen backbone, not necessarily an additive weight update. Visible contexts and preceding agents' sequences can enter the corresponding token likelihoods for the more general families. A language action is a sequence of tokens (including termination); its likelihood is the product of token conditionals. The observation and policy backbones may differ within an agent and across agents; sharing is optional. Soft prompts, feature modulation and generated or gated low-rank updates are compatible with the SALM interface~\citep{haq2026salm,hu2022lora,lester2021power,perez2018film,ha2017hypernetworks}.

\subsection{Heterogeneous directed organization}
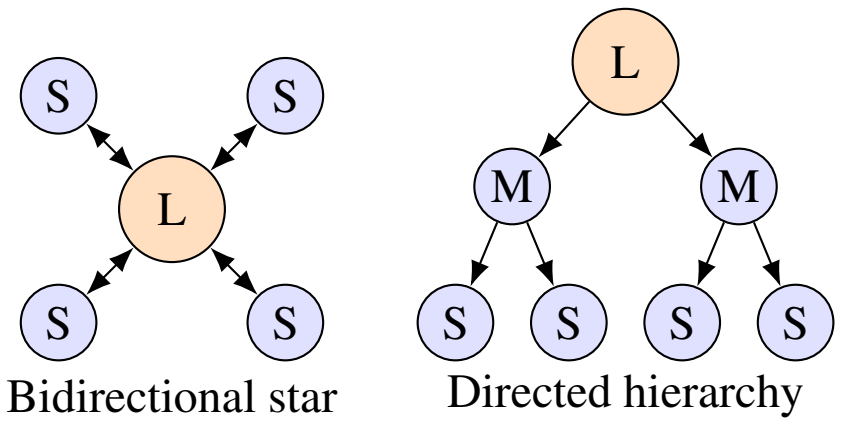
\begin{figure}[t]
\centering
\begin{tikzpicture}[scale=.75,>=Latex,n/.style={circle,draw,fill=blue!12,minimum size=5mm,inner sep=0pt},c/.style={circle,draw,fill=orange!25,minimum size=7mm,inner sep=0pt},every node/.style={font=\footnotesize}]
\node[c](a) at(0,0){L};\foreach \x/\y/\i in {-1/1/b,1/1/c,-1/-1/d,1/-1/e}{\node[n](\i) at(\x,\y){S};\draw[<->](a)--(\i);}
\node at(0,-1.65){Bidirectional star};
\node[c](f) at(4,1.3){L};\node[n](g) at(3,.2){M};\node[n](h) at(5,.2){M};\node[n](i) at(2.5,-1){S};\node[n](j) at(3.5,-1){S};\node[n](k) at(4.5,-1){S};\node[n](l) at(5.5,-1){S};
\draw[->](f)--(g);\draw[->](f)--(h);\draw[->](g)--(i);\draw[->](g)--(j);\draw[->](h)--(k);\draw[->](h)--(l);\node at(4,-1.65){Directed hierarchy};
\end{tikzpicture}
\caption{Illustrative heterogeneous organizations under a one-to-one correspondence between latent nodes and agents. L/M/S denote larger, medium and smaller associated backbones. The directed hierarchy shown connects adjacent levels only; more general directed and skip-level connections are possible.}
\label{fig:topologies}
\end{figure}
A bidirectional star lets a central node integrate worker evidence and redistribute it, while a directed hierarchy may connect a node to any subset of lower levels. Larger backbones can read central or higher-level nodes; smaller backbones may specialize in execution. A purely downward topology requires direct routing or separate upward edges if higher levels are to receive worker evidence. Internal-only models must feed their representations back into the graph to affect the collective; their external actions can be fixed null actions. These are architectural possibilities, not tested performance claims. Disconnected and fully connected graphs provide useful controls; graph disconnection alone does not guarantee probabilistic isolation (Appendix~\ref{app:isolation}).

\section{Bayesian Inference}
\label{sec:inference}
We derive Bayesian inference for the controlled graph-valued model~\citep{kaelbling1998pomdp,doucet2001smc}. We use a centralized observed history; local textual visibility does not imply decentralized filtering. Appendix~\ref{app:filter} derives the unrestricted trajectory recursion and its first-order reduction.

\subsection{Filtering and action selection}
The predictive graph belief is $p(G_t\mid H_t)$ under first-order dynamics. After receiving $X_t$, Bayes' rule gives
\begin{equation}
 p(G_t\mid H_t,X_t)=\frac{p(X_t\mid G_t,H_t)p(G_t\mid H_t)}{p(X_t\mid H_t)}.
 \label{eq:obsbayes}
\end{equation}
The observation normalizer is the integral of the numerator. A joint policy acting on the inferred graph belief is
\begin{align}
\overline\Pi_\psi(A_t\mid H_t,X_t)=\int &\Pi_\psi(A_t\mid G_t,H_t,X_t)\nonumber\\
 &\times p(G_t\mid H_t,X_t)\,dG_t.\label{eq:mixpolicy}
\end{align}
For controlled interaction, we assume the action-generation algorithm receives only $(H_t,X_t)$ and randomization conditionally independent of the latent state. Its actual conditional action law is therefore $p_{\mathrm{ctrl}}(A_t\mid G_t,H_t,X_t)=\overline\Pi_\psi(A_t\mid H_t,X_t)$, while $\Pi_\psi$ remains the graph-conditioned component policy. This is an information-access assumption, not a consequence of Eq.~\eqref{eq:mixpolicy}. Under it, self-generated actions do not supply an additional likelihood factor. An externally observed action with additional latent information instead reweights the belief by its conditional action likelihood. We also assume the observation, reward and transition mechanisms remain fixed when changing the controller; Appendix~\ref{app:filter} makes the two joint laws explicit.

For self-generated controls, receiving $R_t$ yields
\begin{equation}
 p(G_t\mid H_{t+1})=\frac{p(R_t\mid G_t,X_t,A_t)p(G_t\mid H_t,X_t)}{p(R_t\mid H_t,X_t,A_t)}.
\end{equation}
The graph then propagates:
\begin{align}
 p(G_{t+1}\mid H_{t+1})=\int &p(G_{t+1}\mid G_t,X_t,A_t,R_t)\nonumber\\
 &\times p(G_t\mid H_{t+1})\,dG_t.\label{eq:prop}
\end{align}
All integrals include sums for discrete graph variables. The unrestricted model replaces $G_t$ by the trajectory $G_{1:t}$ and propagates its joint law; known fixed connectivity replaces $G_t$ by $Z_t$ everywhere. When reward is not modeled as evidence its likelihood correction is omitted, but realized feedback can still be an input to the transition in a reward-conditioned observation model (Appendix~\ref{app:learning}).

\subsection{Particle inference and learned proposals}
A predictive belief can be approximated by $K$ weighted whole-graph particles. With the bootstrap proposal, observation correction multiplies weights by $p(X_t\mid G_t^{(k)},H_t)$ and reward correction by $p(R_t\mid G_t^{(k)},X_t,A_t)$. Normalize after each correction, then propagate via the transition. Resampling selects whole graphs with shared ancestry, not independent nodes. The observation-conditioned alternative proposes $G_t$ from $q_\nu(G_t\mid G_{1:t-1},H_t,X_t)$ before action selection; its incremental observation weight includes
\begin{equation}
 \frac{p(G_t\mid G_{1:t-1},H_t)\,p(X_t\mid G_{1:t},H_t)}{q_\nu(G_t\mid G_{1:t-1},H_t,X_t)}.
\end{equation}
The prior replaces the transition at $t=1$. This proposal can concentrate on plausible graphs while remaining causal. Appendix~\ref{app:smc} gives the full weight recursion, the locally optimal proposal, and the evidence estimator with resampling. After reward, a retrospective proposal can revise the current graph using $H_{t+1}$; the next-graph proposal can likewise condition on the realized reward. Appendix~\ref{app:rewardproposal} derives these alternatives and distinguishes them from smoothing. The proposal construction follows sequential importance sampling~\citep{gordon1993novel,doucet2001smc,naesseth2018vsmc}.

\subsection{Deterministic HIVE}
With a point initial graph and Dirac transition at $F_\theta(G_t,X_t,A_t,R_t)$, every filtering law is a point mass, provided the modeled observations and rewards have positive likelihood. Likelihood reweighting cannot move a single atom; only the transition assimilates information into the graph. Stochastic HIVE permits both direct graph updates and likelihood reweighting. A deterministic transition with an uncertain initial graph is not a deterministic belief. See Appendix~\ref{app:dirac}. With private local observations and independent policies, stochastic HIVE can fuse current cross-agent evidence through likelihood reweighting before action selection; a point-mass belief cannot. Its graph-mediated effect enters at the next event through the same single transition. This is a consequence of the model, not a need for an additional transition. If a task requires all evidence to be assimilated before an answer, observation-only events with null actions may precede the decision event in both variants. Jointly visible observations or explicit same-round communication can provide additional paths. Comparisons should match event timing and information access; stochastic reweighting is useful only to the extent that predictive hypotheses support the evidence.

\begin{algorithm}[t]
\caption{One controlled HIVE event (bootstrap filter)}
\label{alg:event}
\begin{algorithmic}[1]
\REQUIRE Predictive graph particles $G_t^{(k)}$, weights $w_t^{-,(k)}$; history $H_t$
\STATE Receive joint observation $X_t$
\STATE $w_t^{X,(k)}\gets w_t^{-,(k)}p_\theta(X_t\mid G_t^{(k)},H_t)$; normalize
\STATE Draw one index $k^*\sim\operatorname{Cat}(w_t^X)$
\STATE Generate $A_t\sim\Pi_\psi(\cdot\mid G_t^{(k^*)},H_t,X_t)$ using adapted policies
\STATE Execute $A_t$; receive $R_t$
\STATE $w_t^{R,(k)}\gets w_t^{X,(k)}p_\theta(R_t\mid G_t^{(k)},X_t,A_t)$; normalize
\STATE Optionally resample whole graphs using $w_t^R$; reset weights to $1/K$ if resampled
\STATE Encode completed interactions $h_t^i=E_i(x_t^i,a_t^i,r_t^i,r_t^0)$
\STATE Draw $G_{t+1}^{(k)}\sim p_\theta(\cdot\mid G_t^{(k)},X_t,A_t,R_t)$ for each retained ancestor
\STATE Carry the retained weights as $w_{t+1}^{-,(k)}$; append event to $H_t$
\STATE \textbf{Return} next predictive belief and history $H_{t+1}$
\end{algorithmic}
\end{algorithm}
Algorithm~\ref{alg:event} uses a modeled reward and self-generated controls. Omit the reward correction when no reward likelihood is modeled. With a Dirac prior and transition, use $K=1$, unit weights and the deterministic graph update; there is no resampling. For an observation-informed proposal, delay the next-graph draw until the next observation arrives and replace its observation multiplier by the proposal-corrected ratio (Appendix~\ref{app:smc}); do not propagate twice.

\subsection{Shared uncertainty and action dependence}
Even if $\Pi(A_t\mid G_t,H_t,X_t)=\prod_i\pi_i(a_t^i\mid G_t,H_t,X_t)$, the deployed mixture need not give independent actions. For square-integrable action statistics $f_i,f_j$, with $i\ne j$, let $\mu_i(g)$ be the mean of $f_i(a_t^i)$ under the component at graph $g$. The latent variable in this mixture calculation is the internal graph draw, not the hidden state of the controlled model. The law of total covariance gives
\begin{align}
&\operatorname{Cov}(f_i(a_t^i),f_j(a_t^j)\mid H_t,X_t)\nonumber\\
&=\operatorname{Cov}_{G_t\mid H_t,X_t}(\mu_i(G_t),\mu_j(G_t)).
\end{align}
Shared graph uncertainty can therefore induce dependence but does not guarantee it. Joint sampling draws one graph particle for all agents, then draws the joint action from that component. Independent particle draws for each agent generally produce a different joint law. Autoregressive policies allow additional dependence even at fixed graph. Appendix~\ref{app:policy} proves these statements.

\section{Learning and Cooperative Control}
\label{sec:training}
\subsection{World-model learning}
Let $\theta$ parameterize the world model, $\psi$ the policy and $\nu$ the proposal. For a fixed sequence of controls, the controlled complete-data law is the product of the prior, emission, reward and transition kernels in Eq.~\eqref{eq:first}, with the action mechanism fixed externally. For a history-based stochastic controller, its action factor is constant in the latent trajectory at fixed data and cancels from the posterior. We use causal conditioning $\Vert A_{1:T}$ to distinguish this from retrospective conditioning on future actions. The world-model objective is
\begin{equation}
 \mathcal L_{\mathrm{WM}}=-\log p_\theta(X_{1:T},R_{1:T}\Vert A_{1:T}).
\end{equation}
Deterministic recurrence allows exact likelihood evaluation and backpropagation through time. For stochastic graphs we can optimize a trajectory ELBO,
\begin{align}
\mathcal J_{\mathrm{ELBO}}=\E_{q_\nu}\left[\log\frac{p_\theta(X_{1:T},R_{1:T},G_{1:T+1}\Vert A_{1:T})}{q_\nu(G_{1:T+1}\mid H_{T+1})}\right],
\end{align}
or the filtering variational objective~\citep{maddison2017fivo,naesseth2018vsmc,le2018aesmc}
\begin{equation}
\mathcal J_{\mathrm{FIVO}}=\E_{\mathrm{SMC}}\left[\sum_t(\log\widehat c_t^X+\log\widehat c_t^R)\right],
\end{equation}
where, for the observation-informed proposal (with retained ancestor weights after reward correction, reset to $1/K$ if resampled),
\begin{align*}
\widehat c_t^X&=\sum_k w_{t-1}^{R,(k)}\frac{p_\theta(G_t^{(k)}\mid G_{t-1}^{(k)},X_{t-1},A_{t-1},R_{t-1})}{q_\nu(G_t^{(k)}\mid G_{1:t-1}^{(k)},H_t,X_t)}\\
&\qquad\times p_\theta(X_t\mid G_t^{(k)},H_t),\\
\widehat c_t^R&=\sum_k w_t^{X,(k)}p_\theta(R_t\mid G_t^{(k)},X_t,A_t).
\end{align*}
At $t=1$, $\widehat c_1^X=K^{-1}\sum_k p_\theta(G_1^{(k)})p_\theta(X_1\mid G_1^{(k)})/q_\nu(G_1^{(k)}\mid X_1)$. For the bootstrap proposal the transition-to-proposal ratio cancels (and the initial proposal equals the prior). For a valid SMC estimator the product is unbiased for the controlled evidence, and Jensen's inequality yields the bound. The log estimator and its gradient are not generally unbiased. Alternatively Fisher's identity expresses the exact likelihood gradient as a smoothing expectation of the complete-data score. Appendix~\ref{app:learning} derives these results and the expanded KL terms.

\subsection{Imitation and cooperative reinforcement learning}
Behavior cloning maximizes the likelihood of expert actions under the deployed marginal policy, $\mathcal L_{\mathrm{BC}}=-\sum_t\log\overline\Pi_\psi(A_t\mid H_t,X_t)$. A particle estimate uses $\sum_k w_t^{X,(k)}\Pi_\psi(A_t\mid G_t^{(k)},H_t,X_t)$ inside the logarithm. This is not a product of separate marginal agent likelihoods. We treat expert actions as controls by default; scoring them for imitation does not require belief reweighting. If an expert possesses additional latent information, an explicitly modeled expert likelihood may instead correct the belief, with care to avoid a training--deployment information mismatch. Treating such data as controls is not in general maximum likelihood for the observational data or a guarantee of identifying interventional dynamics.

Let $u(R_t)=r_t^0+\sum_i\lambda_i r_t^i$ and $U_t=\sum_{s=t}^T\gamma^{s-t}u(R_s)$. With an action-independent baseline $V_t$, the cooperative likelihood-ratio gradient~\citep{williams1992reinforce} is
\begin{align}
 \nabla_\psi J=\E\Big[\sum_t\gamma^{t-1}(U_t-V_t)\nonumber\\
 \qquad\times\nabla_\psi\log\overline\Pi_\psi(A_t\mid H_t,X_t)\Big].
\end{align}
For a frozen world model, differentiating the joint mixture gives the responsibility-weighted score
\begin{align}
&\nabla_\psi\log\overline\Pi_\psi(A_t\mid H_t,X_t)\nonumber\\
&\qquad=\sum_k\chi_t^{(k)}\nabla_\psi\log\Pi_\psi(A_t\mid G_t^{(k)},H_t,X_t),\nonumber\\
&\chi_t^{(k)}=\frac{w_t^{X,(k)}\Pi_\psi(A_t\mid G_t^{(k)},H_t,X_t)}{\sum_jw_t^{X,(j)}\Pi_\psi(A_t\mid G_t^{(j)},H_t,X_t)}.
\end{align}
The component score decomposes across independent or autoregressive agents. These responsibilities are not environmental belief updates. If graph inference depends on policy parameters, the derivative must include that dependence. Appendix~\ref{app:policy} gives the full derivation and distinguishes exact belief policies from finite-particle implementations.

\subsection{Joint learning of collective communication}
Prediction alone can train the interaction encoders and graph dynamics. Policy learning can instead use a frozen world model, or jointly train the communication mechanism with predictive and decision objectives. For nonnegative coefficients $\lambda_{\mathrm{WM}},\lambda_{\mathrm{BC}},\lambda_{\mathrm{RL}}$, a joint objective is
\begin{align}
\mathcal L_{\mathrm{joint}}(\theta,\psi,\nu)={}&\lambda_{\mathrm{WM}}\mathcal L_{\mathrm{WM}}(\theta,\nu)\nonumber\\
 &+\lambda_{\mathrm{BC}}\mathcal L_{\mathrm{BC}}(\theta,\psi,\nu)\nonumber\\
 &-\lambda_{\mathrm{RL}}J(\theta,\psi,\nu).\label{eq:jointlearning}
\end{align}
Here the world-model loss can be negative log likelihood or a negative variational bound; coefficients can be set to zero or scheduled, and demonstration and on-policy data need not coincide. In deterministic HIVE, policy gradients can flow through the adaptation networks and recurrent graph computation into earlier interaction encoders. For stochastic HIVE, the policy score depends on both particle weights and graph locations, with additional score terms for parameter-dependent discrete inference draws. Appendix~\ref{app:jointlearning} details these derivatives. Joint training does not change the event-level probabilistic model or turn actions into Bayesian evidence.

\subsection{Resource and evaluation considerations}
For known static graphs with bounded local contexts, persistent node storage is $O(K\sum_n d_n)$, independent of the number of past events. Retaining full trajectories or visible history grows memory with the horizon. Message passing scales with graph edges, rounds and feature widths; observation/policy scoring can require $KN$ adapted model evaluations per event, even if only one shared component is used for generation. Full adapted LLM emissions require likelihood evaluation for every agent and particle; full-mixture imitation or RL scoring has a similar cost. With a frozen belief, a sampled-component RL score can instead evaluate only the $N$ selected policy factors (Appendix~\ref{app:jointlearning}), at potentially higher variance. Lightweight normalized observation heads for structured observations and reward heads can reduce cost during development. A head predicting an embedding is a likelihood for that representation, not automatically for raw text; the observation variable and normalization must be specified accordingly. Particle degeneracy, representation bottlenecks and adaptation overhead may dominate benefits. Communication efficiency must be tested with matched token/bit, latency, parameter and compute budgets rather than inferred from latent dimension alone. Jointly optimized graph communication, heterogeneous hierarchies, dynamic connectivity and calibrated beliefs on natural-language tasks are open directions.

\section{Related Work}
\label{sec:related}

\paragraph{Dec-POMDPs and cooperative multi-agent RL.}
Cooperative decision-making under partial observability is formalized by Decentralized POMDPs~\citep{oliehoek2016decpomdp}.
Deep MARL largely adopts Centralized Training with Decentralized Execution (CTDE), including value factorization (QMIX~\citep{rashid2018qmix}), centralized critics (MADDPG~\citep{lowe2017maddpg}, COMA~\citep{foerster2018coma}), and multi-agent PPO (MAPPO~\citep{yu2022mappo}).
HIVE shares CTDE's multi-agent cooperative setting but replaces monolithic state vectors with an explicit probabilistic graph world model $G_t$ whose realizations dynamically adapt frozen pretrained LLMs.
Crucially, we distinguish HIVE's centralized graph filtering from fully decentralized Dec-POMDP belief maintenance.

\paragraph{Learned multi-agent communication.}
RIAL and DIAL~\citep{foerster2016rialdial}, CommNet~\citep{sukhbaatar2016commnet}, and TarMAC~\citep{das2019tarmac} learn continuous or discrete inter-agent message vectors end-to-end via backpropagation or RL.
While CommNet and TarMAC pass ephemeral per-step activation messages directly between agent policies, HIVE maintains a \emph{persistent probabilistic graph state} $G_t$ decoupled from the agent count ($M$ independent of $N$), governed by generative world-model transitions, Bayesian observation likelihoods, and latent-conditioned LLM weight/prompt adaptation.

\paragraph{Graph neural networks and graph-structured world models.}
Graph Neural Networks~\citep{scarselli2009gnn}, Gated Graph Neural Networks~\citep{li2016ggnn}, Message Passing Neural Networks~\citep{gilmer2017mpnn}, and Graph Networks~\citep{battaglia2018relational} provide relational inductive biases over entities and edges.
Contrastive Structured World Models (C-SWM~\citep{kipf2020cswm}) and Graph Convolutional RL (DGN~\citep{jiang2020dgn}) apply GNNs to object-centric dynamics and agent-neighbor graphs.
HIVE uses graph message passing to parameterize stochastic graph transitions and Bayesian filtering over $G_t$, coupling graph states to pretrained language models via structured read/write routes.

\paragraph{Multi-agent LLM systems.}
Frameworks such as CAMEL~\citep{li2023camel}, AutoGen~\citep{wu2024autogen}, MetaGPT~\citep{hong2024metagpt}, and Generative Agents~\citep{park2023generative} orchestrate multiple LLM agents via explicit natural-language conversations, role prompts, or structured textual workflows.
HIVE represents a distinct paradigm: rather than communicating solely through natural-language transcripts, agents fuse private evidence through a shared persistent probabilistic latent graph that directly modulates each agent's frozen LLM computation.
Explicit text communication remains compatible with HIVE as an optional action/observation channel, cleanly separated from latent graph transfer.

\paragraph{Latent-conditioned LLM adaptation and sequential SMC.}
HIVE extends the read--transition--write abstraction of Recursive SALM~\citep{haq2026salm}, which adapts a single pretrained predictor through persistent latent-state filtering. HIVE separates observations and actions and shares a graph-valued belief across agents. It builds on parameter-efficient LLM adaptation~\citep{hu2022lora,lester2021power,perez2018film,ha2017hypernetworks}, sequential weight generation~\citep{haq2026latenttrack}, recurrent LLM memory~\citep{bulatov2022rmt}, and variational SMC~\citep{gordon1993novel,doucet2001smc,maddison2017fivo,naesseth2018vsmc,le2018aesmc,igl2018dvrl}, generalizing single-agent state-augmented predictors to graph-structured multi-agent world models and joint policies.

\section{Preliminary Component Validation}
\label{sec:experiments}
Evaluation is ongoing. We summarize preliminary controlled experiments, distinguishing pretrained-language-model transfer diagnostics from finite-state and toy-language-model pilots. They are component tests rather than evidence of general multi-agent intelligence. Appendix~\ref{app:experiments} retains the detailed pretrained-backbone protocol; Appendix~\ref{app:pilot_results} gives the additional pilots. These tests were conducted with the earlier reward-after-transition formulation or without reward likelihoods; they do not validate the newly proposed reward-conditioned recurrence.

\paragraph{Bayesian filtering.} On a finite-state two-agent reference, increasing the particle count from 8 to 2048 reduced mean total variation from the exact filter from $0.2496$ to $0.0130$. Fusing the two observation channels improved exact final MAP accuracy from $0.473$ (agent 1 only) or $0.453$ (agent 2 only) to $0.773$. These results validate the finite reference, not calibration of an LLM-derived likelihood.

\paragraph{Graph-mediated LLM transfer.} On four complementary private-evidence episodes using frozen Qwen2.5-0.5B-Instruct, the connected graph reduced joint policy NLL to $1.2986$ nats versus $1.4741$ disconnected and induced counterfactual partner-output TV $0.4025$ versus approximately zero. These are in-sample deterministic tests; the graph is a fixed random reservoir during policy-only optimization. On 16 training episodes the connected model attained $87.5\%$ joint teacher-forced accuracy, not held-out accuracy.

\paragraph{Imitation and reinforcement learning.} In a two-agent toy model, an autoregressive policy achieved held-out expert log-likelihood $-0.748$ nats per joint step versus $-0.943$ for the conditionally independent policy. In a separate SignalGame pilot, cooperative REINFORCE increased fresh-set success from $51.6\%$ to $63.3\%$ across three seeds using a frozen finite world model. In a radar-search pilot, a trained graph improved held-out imitation likelihood but not closed-loop discovery. No graph-fusion advantage is established by the RL pilot.

\paragraph{Open evaluation.} Matched held-out natural-language tasks, larger $M\ne N$ graphs, uncertainty calibration without privileged supervision, end-to-end policy-and-world-model optimization, and comparisons against explicit language communication and dimension/parameter-matched monolithic latents remain future work. The pilot protocols do not prescribe the proposed architecture or training schedule.

\section{Conclusion}
\label{sec:conclusion}
HIVE proposes a complementary axis for scaling intelligence: learning the organization and collective computational adaptation of interacting models, rather than relying exclusively on increasing individual model capacity. Building on SALM, HIVE extends persistent state-conditioned adaptation from a single pretrained language model to a collective of heterogeneous, interacting models. The latent graph is not merely a shared memory: its learned dynamics integrate distributed experience, and its node states generate distinct adaptations of individual observation and policy networks. This couples agents at the level of computation, permitting information acquired by one model to alter how another predicts and acts without requiring a linguistic message. Graph structure and learned routing shape the pathways through which these adaptations develop; a distribution over graphs supports competing collective hypotheses and coordinated decisions under uncertainty. The resulting system can learn how information is encoded, propagated, retained, and translated into changes in the computation of other models. HIVE thereby makes collective organization, distributed memory, and latent communication explicit architectural dimensions for scaling multi-agent intelligence. Predictive training learns graph dynamics, and joint optimization can additionally shape their communication and adaptation pathways by collective decision objectives. Even fixed admissible connectivity permits learned functional organization. The preliminary results test individual mechanisms; natural-language generalization, communication efficiency, and heterogeneous organization remain subjects of ongoing empirical evaluation.

\section*{AI Use Statement}
AI-assisted software engineering and writing tools (large language models) were used to assist with literature verification, mathematical consistency auditing, experiment orchestration code, LaTeX formatting, and drafting prose. Preliminary experiments are reported as originally conducted; no new runs were performed for this revision.

\section*{Impact Statement}
This paper develops a theoretical and architectural framework for cooperative multi-agent language models mediated by structured probabilistic latent graphs. Improved distributed information fusion and coordination among language-model agents could benefit collaborative reasoning, multi-sensor decision-making, and distributed scientific workflows, while also introducing multi-agent governance challenges such as opacity of latent inter-agent information transfer and emergent coordination failure modes. Any safety-critical deployment should incorporate explicit route-isolation audits, counterfactual influence measurements, and human-interpretable monitoring.

\bibliography{references}
\bibliographystyle{icml2027}

\newpage
\appendix
\onecolumn
\section{Notation}
\label{app:notation}
\begin{center}\small
\begin{tabular}{@{}ll@{}}\toprule
Symbol & Meaning \\\midrule
$N,M,T,K,L$ & Number of agents, nodes, events, particles, message-passing rounds \\
$G_t=(W_t,Z_t)$ & Graph-valued latent state \\
$W_t,W_{t,uv}$ & Directed adjacency matrix; binary mask or explicit edge weights \\
$Z_t=(z_{1,t},\ldots,z_{M,t})$ & Collection of node vectors; $z_{n,t}\in\mathbb R^{d_n}$ \\
$X_t,A_t,R_t$ & Joint observation, action, reward \\
$x_t^i,a_t^i,r_t^i,r_t^0$ & Agent $i$ observation, action, individual reward; collective reward \\
$H_t$ & Observed history $(X_{<t},A_{<t},R_{<t})$ \\
$\mathsf H_{i,t}^{\mathrm{obs}},\mathsf H_{i,t}^{\mathrm{act}}$ & Contextual LLM token embeddings (not interaction history) \\
$h_t^i,h_t$ & Encoded agent interaction; collection of all agent encodings \\
$\mathcal N_W(n)$ & Incoming neighbors of node $n$ under binary adjacency $W$ \\
$\mathcal R_n,\mathcal S_i^b$ & Optional input agent subset; optional readout node subset for pathway $b$ \\
$z_{n,t}^{(\ell)},m_{n,t}^{(\ell)}$ & Internal graph-layer representation and aggregated message \\
$\beta_{mn,t}^{(\ell)}$ & Learned graph-attention coefficient from node $m$ to node $n$ \\
$D_i^b,\alpha_{i,t}^b$ & Graph-to-adaptation network and its output, $b\in\{\mathrm{obs},\mathrm{pol}\}$ \\
$\theta_{0,i}^b$ & Frozen pretrained backbone parameters \\
$\theta,\psi,\nu,\eta$ & Trainable world model, policy, proposal, critic parameters \\
$\Pi_\psi,\overline\Pi_\psi,\pi_{\psi_i}$ & Graph-conditioned joint, belief-marginalized joint, individual policy \\
$q_\nu$ & Proposal / variational trajectory distribution \\
$w_t^{-,(k)},w_t^{X,(k)},w_t^{R,(k)}$ & Predictive, observation-corrected, reward-corrected particle weights \\
$\widehat c_t^X,\widehat c_t^R,\widehat{\mathcal E}_T$ & Estimated observation/reward normalizers and controlled evidence \\
$\chi_t^{(k)}$ & Responsibility of policy mixture component $k$ \\
$\gamma,u(R_t),U_t,V_t$ & Discount, scalar utility, discounted reward-to-go, baseline \\
$\widetilde w_t^{(k)}$ & Unnormalized trajectory importance weight \\
$\mu_i(G_t)$ & Mean of an action statistic under component policy \\
$\bar G_t$ & Deterministic graph state \\
$F_\theta$ & Graph transition parameterization / deterministic update \\
$\mathcal L_{\mathrm{WM}},\mathcal L_{\mathrm{BC}}$ & World-model and behavior-cloning losses \\
$\mathcal J_{\mathrm{ELBO}},\mathcal J_{\mathrm{FIVO}},J$ & Variational bounds and expected cooperative utility \\
$\delta_g$ & Point probability measure at $g$ \\
$\Vert A_{1:T}$ & Causal conditioning on realized controls \\
\bottomrule\end{tabular}\end{center}
Indices $i,j$ refer to agents, $n,u,v$ to graph nodes, $k$ to particles, and $\ell$ to message-passing rounds. Superscript $<i$ means the sequence of earlier agents in a chosen order; subscript $<t$ means previous events. Integrals over graphs include sums over discrete variables, and expressions involving densities assume suitable dominating measures. Point-mass cases are interpreted as probability kernels rather than ordinary Lebesgue densities.

\subsection{Networks and subnetworks}
\label{app:networks}
\begin{center}\small
\begin{tabular}{@{}lp{8.1cm}p{3.1cm}@{}}\toprule
Network & Function & Parameter status \\\midrule
$E_i$ & Encodes completed observations, actions and optional rewards & Trainable; optional frozen feature extractor \\
$F_{\mathrm{in},n}$ & Assimilates encoded interactions into node $n$ before message passing & Trainable; optional local access \\
$F_n^{(\ell)}$ & Node update at graph computation layer $\ell$ & Trainable; may share across nodes/layers \\
$F_{\mathrm{out}}$ & Maps final graph representations to transition law or deterministic next state & Trainable \\
$F_\theta$ & Composite graph transition parameterization & Trainable \\
$D_i^{\mathrm{obs}}$ & Generates observation backbone adaptation from graph & Trainable \\
$D_i^{\mathrm{pol}}$ & Generates policy backbone adaptation from graph & Trainable \\
$p_{\theta_{0,i}^{\mathrm{obs}}}$ & Observation backbone with generated adaptation & Frozen backbone \\
$p_{\theta_{0,i}^{\mathrm{pol}}}$ & Policy backbone with generated adaptation & Frozen backbone \\
$q_\nu$ & Inference or proposal network & Optional, trainable \\
$p_\theta(R_t\mid\cdot)$ & Reward prediction distribution & Optional, trainable \\
$V_\eta$ & Value network for policy optimization & Optional, trainable \\\bottomrule
\end{tabular}
\end{center}
Backbones, encoders and adaptation generators may be shared or distinct, subject to the desired architecture. Policy-only optimization may freeze the world-model subnetworks; bootstrap filtering requires no separate learned proposal.

\section{Joint Law, Specializations and Graph Structure}
\label{app:joint}
\label{app:expanded_math}
\subsection{Unrestricted chain rule}
Ordering all variables as $G_1,X_1,A_1,R_1,G_2,\ldots,X_T,A_T,R_T,G_{T+1}$, apply $p(y_{1:m})=\prod_{j=1}^m p(y_j\mid y_{<j})$. The conditioning set for the four factors at event $t$ is respectively $(G_{1:t},H_t)$, $(G_{1:t},H_t,X_t)$, $(G_{1:t},H_t,X_t,A_t)$ and $(G_{1:t},H_{t+1})$. This yields Eq.~\eqref{eq:joint}. With $C=(G_{1:t},H_t,X_t,A_t)$, the two reward orderings obey
\begin{equation}
 p(R_t,G_{t+1}\mid C)=p(R_t\mid C)p(G_{t+1}\mid C,R_t)=p(G_{t+1}\mid C)p(R_t\mid C,G_{t+1}).
\end{equation}
Dropping reward from the first transition imposes $G_{t+1}\perp R_t\mid C$; dropping $G_{t+1}$ from the last reward law imposes the same restriction. In general the two orderings with separately imposed restrictions are not interchangeable. We adopt reward before transition so actual feedback may enter the graph recurrence.

\subsection{Independent restrictions}
First-order emissions and policies retain $H_t$ but remove $G_{<t}$; first-order transition and reward remove $G_{<t}$ and $H_t$. Graph sufficiency then removes $H_t$ from emissions and policies, yielding Eq.~\eqref{eq:first}. In addition, one may remove $X_t$ from the policy, remove $X_t$ or both $X_t,A_t$ from the reward, and remove any subset of $X_t,A_t,R_t$ from the transition. Each removal is a conditional-independence assumption. The passive recursive, autonomous, action-conditioned and active recursive regimes in Table~\ref{tab:regimes} are examples, not an exhaustive list. The passive SALM turn-level likelihood treats the query as supplied and models the response, so recovering it also requires the corresponding observation factorization and no controlled action or reward.

For any permutation of agent indices, the chain rule gives
\begin{align}
 p(X_t\mid G_{1:t},H_t)&=\prod_{i=1}^{N}p_i(x_t^i\mid G_{1:t},H_t,x_t^{<i}),\\
 \Pi(A_t\mid G_{1:t},H_t,X_t)&=\prod_{i=1}^{N}\pi_i(a_t^i\mid G_{1:t},H_t,X_t,a_t^{<i}).
\end{align}
Removing $x_t^{<i}$ or $a_t^{<i}$ is conditional independence across agents. Removing other agents' observations from the policy is a separate visibility restriction. A graph-only policy may remain autoregressive, $\prod_i\pi_i(a_t^i\mid G_t,a_t^{<i})$, or factorize, $\prod_i\pi_i(a_t^i\mid G_t)$. These are restrictions of the graph-conditioned joint policy, not necessarily of the belief-marginalized policy.

\subsection{Dynamic, known static, and unknown static graphs}
The graph transition follows directly from the chain rule:
\begin{align}
 p(G_{t+1}\mid G_{1:t},H_{t+1})&=p(W_{t+1}\mid W_{1:t},Z_{1:t},H_{t+1})\\
 &\quad\times p(Z_{t+1}\mid W_{1:t+1},Z_{1:t},H_{t+1}).\nonumber
\end{align}
The first-order version is
\begin{align}
&p(G_{t+1}\mid G_t,X_t,A_t,R_t)\nonumber\\
&=p(W_{t+1}\mid W_t,Z_t,X_t,A_t,R_t)\,p(Z_{t+1}\mid W_{t+1},W_t,Z_t,X_t,A_t,R_t).
\end{align}
For known constant $W$, the initial and transition measures are supported on that matrix, so
\begin{equation}
 p(dW_t,dZ_t\mid H_t)=\delta_W(dW_t)p(dZ_t\mid H_t).
\end{equation}
Replacing $G_t$ by $Z_t$ leaves all filtering and learning formulas unchanged. A constant but unknown matrix instead has prior $p(W)p(Z_1\mid W)$ and transition $\delta_{W_t}(dW_{t+1})$. Its posterior satisfies
\begin{equation}
 p(W,Z_{1:t}\mid H_t)=p(W\mid H_t)p(Z_{1:t}\mid W,H_t).
\end{equation}
For controlled actions, marginal Bayes updates give
\begin{equation}
 p(W\mid H_{t+1})\propto p(W\mid H_t)p(X_t\mid W,H_t)p(R_t\mid W,H_t,X_t,A_t).
\end{equation}
For example, $p(X_t\mid W,H_t)=\int p(X_t\mid W,Z_t,H_t)p(Z_t\mid W,H_t)dZ_t$ under first-order emissions. The reward likelihood similarly averages the observation-corrected conditional node belief. The connectivity is inferred jointly with the node states. Resampling without rejuvenation can permanently discard candidate connectivities; posterior-preserving MCMC or structured marginalization may help. Identifiability of $W$ is not guaranteed, and likelihood-based inference over connectivity is not equivalent to optimizing connectivity for future utility.

\section{General and First-Order Bayesian Filtering}
\label{app:filter}
\subsection{Observational and controlled models}
Write $C_t=(H_t,X_t)$ and $g=G_{1:t}$. In the unrestricted observational model, the conditional joint law after observing $X_t$ is
\begin{equation}
 p(g,A_t,R_t\mid C_t)=p(g\mid C_t)\Pi_\psi(A_t\mid g,C_t)p(R_t\mid g,C_t,A_t).
\end{equation}
Thus observing an action changes the latent belief by Bayes' rule:
\begin{equation}
 p(g\mid C_t,A_t)=\frac{\Pi_\psi(A_t\mid g,C_t)p(g\mid C_t)}{\int \Pi_\psi(A_t\mid g',C_t)p(g'\mid C_t)dg'}.
\end{equation}
Marginalizing the policy does not imply conditional independence. For the controlled model we instead assume the actual decision algorithm is $A_t=f_\psi(C_t,U_t)$, with randomization $U_t\perp G_{1:t}\mid C_t$. Hence $A_t\perp G_{1:t}\mid C_t$. We choose its conditional law to be the belief mixture $\overline\Pi_\psi$ defined in Section~\ref{sec:inference} (or its trajectory analogue below). This leaves the component policy graph-conditioned, but the action-generating factor in the controlled joint law is different:
\begin{align}
&p_{\mathrm{ctrl}}(X_{1:T},A_{1:T},R_{1:T},G_{1:T+1})\nonumber\\
&=p(G_1)\prod_{t=1}^T p(X_t\mid G_{1:t},H_t)\overline\Pi_\psi(A_t\mid H_t,X_t)\nonumber\\
&\qquad\times p(R_t\mid G_{1:t},H_t,X_t,A_t)p(G_{t+1}\mid G_{1:t},H_{t+1}).
\end{align}
We assume the other generative kernels are unchanged when the decision mechanism is replaced. This is a controlled-model assumption, not an implication of the chain rule. All beliefs in this law are computed under the controlled model. For a positive-probability action (or almost everywhere for a density), Bayes' rule gives
\begin{equation}
 p_{\mathrm{ctrl}}(g\mid C_t,A_t)=\frac{\overline\Pi_\psi(A_t\mid C_t)p_{\mathrm{ctrl}}(g\mid C_t)}{\overline\Pi_\psi(A_t\mid C_t)}=p_{\mathrm{ctrl}}(g\mid C_t).
\end{equation}
For example, in the controlled model the predicted reward for a chosen action averages $p(R_t\mid g,C_t,A_t)$ over $p_{\mathrm{ctrl}}(g\mid C_t)$; in the observational model it averages over $p(g\mid C_t,A_t)$. The latter can change with the action even when the reward kernel itself does not. The policy mixture uses an internally sampled graph hypothesis, not privileged access to the latent realization appearing in the world-model factors. An informative expert action must be included in observational inference. In what follows, $p$ denotes the law appropriate to the specified action mechanism, and we focus on the controlled specialization.
\subsection{General trajectory recursion}
Initialize $p(G_1\mid H_1)=p(G_1)$. Marginalization and Bayes' rule give
\begin{align}
 p(X_t\mid H_t)&=\int p(X_t\mid G_{1:t},H_t)p(G_{1:t}\mid H_t)\,dG_{1:t},\\
 p(G_{1:t}\mid H_t,X_t)&=\frac{p(X_t\mid G_{1:t},H_t)p(G_{1:t}\mid H_t)}{p(X_t\mid H_t)}.\label{eq:fullobs}
\end{align}
Integrating the graph-conditioned policy against Eq.~\eqref{eq:fullobs} yields the deployed mixture
\begin{equation}
 \overline\Pi_\psi(A_t\mid H_t,X_t)=\int \Pi_\psi(A_t\mid G_{1:t},H_t,X_t)p(G_{1:t}\mid H_t,X_t)\,dG_{1:t}.
\end{equation}
In the observational model, Bayes' rule instead updates the trajectory with an observed informative action as
\begin{equation}
 p(G_{1:t}\mid H_t,X_t,A_t)=\frac{\Pi(A_t\mid G_{1:t},H_t,X_t)p(G_{1:t}\mid H_t,X_t)}{p(A_t\mid H_t,X_t)}.
\end{equation}
For either interpretation the reward update is
\begin{align}
 p(R_t\mid H_t,X_t,A_t)&=\int p(R_t\mid G_{1:t},H_t,X_t,A_t)p(G_{1:t}\mid H_t,X_t,A_t)\,dG_{1:t},\\
 p(G_{1:t}\mid H_{t+1})&=\frac{p(R_t\mid G_{1:t},H_t,X_t,A_t)p(G_{1:t}\mid H_t,X_t,A_t)}{p(R_t\mid H_t,X_t,A_t)}.
\end{align}
The trajectory is extended by the conditional transition:
\begin{equation}
 p(G_{1:t+1}\mid H_{t+1})=p(G_{t+1}\mid G_{1:t},H_{t+1})p(G_{1:t}\mid H_{t+1}).
\end{equation}
Combining the steps under controlled actions yields the normalized recursion
\begin{align}
 p(G_{1:t+1}\mid H_{t+1})&=p(G_{t+1}\mid G_{1:t},H_{t+1})\nonumber\\
 &\quad\times\frac{p(R_t\mid G_{1:t},H_t,X_t,A_t)p(X_t\mid G_{1:t},H_t)p(G_{1:t}\mid H_t)}{p(R_t\mid H_t,X_t,A_t)p(X_t\mid H_t)}.
\end{align}
For informative observed actions include the action-likelihood-to-normalizer ratio. All updates require positive predictive evidence.

\subsection{First-order reduction}
By the first-order emission assumption, integrating $G_{<t}$ out of the numerator and denominator of Eq.~\eqref{eq:fullobs} gives Eq.~\eqref{eq:obsbayes}. By the local reward assumption and controlled action independence,
\begin{align}
 p(G_t\mid H_{t+1})&=\frac{p(R_t\mid G_t,X_t,A_t)p(G_t\mid H_t,X_t)}{\int p(R_t\mid g,X_t,A_t)p(g\mid H_t,X_t)dg}.
\end{align}
Integrate the extended trajectory law over $G_{1:t}$, substitute $p(G_{t+1}\mid G_t,X_t,A_t,R_t)$ for the transition and obtain Eq.~\eqref{eq:prop}. Only the current-state belief is required for latent inference, although the history may still be needed for visible-context factors. Graph sufficiency eliminates this additional explicit history dependence in the predictors. 

\section{Sequential Importance Sampling and Resampling}
\label{app:smc}
\subsection{Trajectory proposal and incremental weights}
For fixed realized controls, the target density at the end of event $t$ is
\begin{align}
&p(G_{1:t+1},X_{1:t},R_{1:t}\Vert A_{1:t})\nonumber\\
&=p(G_1)\prod_{s=1}^{t}p(X_s\mid G_{1:s},H_s)p(R_s\mid G_{1:s},H_s,X_s,A_s)p(G_{s+1}\mid G_{1:s},H_{s+1}).
\end{align}
Consider $q_\nu(G_1)\prod_{s=1}^t q_\nu(G_{s+1}\mid G_{1:s},H_{s+1})$. For any integrable $f$, if the proposal dominates the target, then $\int f(g)p(g)dg=\E_q[f(g)p(g)/q(g)]$. Dividing the target by the proposal and isolating the final factors gives sequential importance sampling without resampling:
\begin{align}
 \widetilde w_1^{(k)}&=p(G_1^{(k)})/q_\nu(G_1^{(k)}),\\
 \widetilde w_{t+1}^{(k)}&=\widetilde w_t^{(k)}p(X_t\mid G_{1:t}^{(k)},H_t)p(R_t\mid G_{1:t}^{(k)},H_t,X_t,A_t)\nonumber\\
 &\qquad\times\frac{p(G_{t+1}^{(k)}\mid G_{1:t}^{(k)},H_{t+1})}{q_\nu(G_{t+1}^{(k)}\mid G_{1:t}^{(k)},H_{t+1})}.
\end{align}
Normalize $w_{t+1}^{-,(k)}=\widetilde w_{t+1}^{(k)}/\sum_j\widetilde w_{t+1}^{(j)}$ to obtain the empirical posterior. Under a bootstrap proposal $q_\nu=p$, the ratio is unity; the bootstrap proposal is not restricted to autonomous dynamics. Indeed, conditional on the ancestor and all current evidence, the transition is exactly the conditional target for the new graph. The current observations and reward can be used to resample ancestors before propagation.

\subsection{Observation-informed proposal}
A more useful proposal may delay propagation until $X_t$ arrives, sampling $G_t^{(k)}\sim q_\nu(\cdot\mid G_{1:t-1}^{(k)},H_t,X_t)$. With normalized post-reward ancestor weights $w_{t-1}^{R,(k)}$ (or equally weighted resampled ancestors), define
\begin{align}
 \widetilde w_t^{X,(k)}&=w_{t-1}^{R,(k)}\frac{p(G_t^{(k)}\mid G_{1:t-1}^{(k)},H_t)p(X_t\mid G_{1:t}^{(k)},H_t)}{q_\nu(G_t^{(k)}\mid G_{1:t-1}^{(k)},H_t,X_t)},\\
 \widehat c_t^X&=\sum_k\widetilde w_t^{X,(k)},\qquad w_t^{X,(k)}=\widetilde w_t^{X,(k)}/\widehat c_t^X.
\end{align}
At $t=1$, use $1/K$ and the initial prior/proposal ratio. If a non-prior initial proposal is normalized before any observation, its estimated initial normalizer must also be retained in an evidence estimate; the observation-informed convention includes this ratio directly in $\widehat c_1^X$. At fixed ancestor the optimal conditional proposal proportional to the transition times the current observation likelihood is
\begin{equation}
 q^*(G_t\mid G_{1:t-1},H_t,X_t)=\frac{p(G_t\mid G_{1:t-1},H_t)p(X_t\mid G_{1:t},H_t)}{\int p(g\mid G_{1:t-1},H_t)p(X_t\mid G_{1:t-1},g,H_t)dg}.
\end{equation}
The importance multiplier is then the denominator, constant conditional on that ancestor. A learned proposal approximates this conditional without requiring its normalization in closed form. The proposal uses only information available before action selection. A proposal using $R_t$ for $G_t$ is also possible for retrospective correction, but cannot be used to select $A_t$ before that reward arrives. See the next subsection.

Draw $k^*\sim\operatorname{Cat}(w_t^{X,(1:K)})$ and then the entire joint action from $\Pi(\cdot\mid G_{1:t}^{(k^*)},H_t,X_t)$. Do not independently redraw graph indices across agents. After observing reward,
\begin{align}
 \widetilde w_t^{R,(k)}&=w_t^{X,(k)}p(R_t\mid G_{1:t}^{(k)},H_t,X_t,A_t),\\
 \widehat c_t^R&=\sum_k\widetilde w_t^{R,(k)},\qquad w_t^{R,(k)}=\widetilde w_t^{R,(k)}/\widehat c_t^R.
\end{align}
Resample whole graph trajectories if desired, for example when $\mathrm{ESS}=1/\sum_k(w_t^{R,(k)})^2$ falls below a threshold. Resampling resets weights to $1/K$; without resampling retain the normalized weights. First-order specialization drops latent ancestors except the previous graph. In dynamic HIVE, factor both prior and proposal into $W_t$ and $Z_t$ factors; their importance correction is the product of the two ratios. Known static connectivity cancels as identical point measures, not as a numerical ratio of delta densities.

\subsection{Reward-informed and smoothing proposals}
\label{app:rewardproposal}
After observing reward, an alternative proposal for the current graph is $q_\nu(G_t\mid G_{1:t-1},H_{t+1})$. For a fixed ancestor trajectory, the locally optimal conditional law is
\begin{align}
 q^*(g\mid G_{1:t-1},H_{t+1})&=\frac{\ell(g)}{\int\ell(g')dg'},\\
 \ell(g)&=p(g\mid G_{1:t-1},H_t)p(X_t\mid G_{1:t-1},g,H_t)\nonumber\\
 &\qquad\times p(R_t\mid G_{1:t-1},g,H_t,X_t,A_t).
\end{align}
The corresponding importance multiplier is $\ell(G_t)/q_\nu(G_t\mid G_{1:t-1},H_{t+1})$. At $t=1$ the prior replaces the transition. This follows by dividing the post-reward target by the proposal, and its conditional variance is zero for $q^*$. To use this as a retrospective replacement, retain the pre-event ancestor population and weights, and recompute the complete event multiplier; do not apply it on top of weights already corrected for the same observation or reward. Alternatively one may use a posterior-invariant rejuvenation kernel. The proposal is not available for the preceding action decision. For externally observed informative actions, include their likelihood in $\ell$. A proposal for the \emph{next} graph, $q_\nu(G_{t+1}\mid G_{1:t},H_{t+1})$, already has access to $R_t$; conditional on the ancestor its optimal form is the generative transition itself. A full-history proposal $q_\nu(G_t\mid G_{1:t-1},H_{T+1})$ instead supports smoothing during training. These choices differ in the information available at the time of inference, not in the underlying target model.

\subsection{Unbiased evidence estimation}
For fixed data and controls, $\widehat{\mathcal E}_T=\prod_{t=1}^T\widehat c_t^X\widehat c_t^R$ estimates $p(X_{1:T},R_{1:T}\Vert A_{1:T})$. Without resampling this product telescopes to $K^{-1}\sum_k\widetilde w^{(k)}$ where each $\widetilde w^{(k)}$ is the complete target/proposal ratio, so expectation gives the target integral. A terminal graph can be sampled from its conditional transition with multiplier one.

For the resampling case, consider successive SMC substeps $j$ (observation proposal, reward correction, and any propagation), with target unnormalized measure $\Gamma_j$ and incremental weighted kernel $Q_j$ satisfying $\Gamma_j(f)=\Gamma_{j-1}(Q_j f)$. A proposal kernel $M_j$ and multiplier $g_j$ define $Q_j f(s)=\int M_j(ds'\mid s)g_j(s,s')f(s')$. Let the unnormalized empirical estimate be $\widehat\Gamma_j(f)=\widehat{\mathcal E}_j\sum_k w_j^{(k)}f(s_j^{(k)})$. Conditional on the preceding weighted particles, the pre-resampling weighted estimate has expectation $\widehat\Gamma_{j-1}(Q_j f)$ by the definition of importance weights. Unbiased resampling preserves this expectation: if offspring counts are $N_k$, then $\E[N_k\mid\text{particles}]=K w_j^{(k)}$, giving $\E[K^{-1}\sum_k N_k f(s_j^{(k)})\mid\text{particles}]=\sum_k w_j^{(k)} f(s_j^{(k)})$. The same holds with no resampling; a decision to resample based on the current weighted population preserves the conditional identity. Starting from unbiased prior importance sampling, the tower property gives $\E[\widehat\Gamma_j(f)]=\Gamma_j(f)$ inductively. Setting $f=1$ at the terminal substep proves unbiasedness of $\widehat{\mathcal E}_T$. The assumptions include target domination, finite normalizers and correctly weighted proposals. Unbiasedness of evidence does not imply unbiasedness of log-evidence or its gradient.

\section{Deterministic Filtering as a Point-Mass Special Case}
\label{app:dirac}
Suppose $p(dG_1)=\delta_{\bar G_1}(dG_1)$ and $p(dG_{t+1}\mid G_t,X_t,A_t,R_t)=\delta_{F_\theta(G_t,X_t,A_t,R_t)}(dG_{t+1})$. For any measurable set $S$ and positive observation likelihood,
\begin{equation}
 p(G_t\in S\mid H_t,X_t)=\frac{\int_S p(X_t\mid g,H_t)\delta_{\bar G_t}(dg)}{\int p(X_t\mid g,H_t)\delta_{\bar G_t}(dg)}=\mathbf1\{\bar G_t\in S\}.
\end{equation}
The reward update (and any informative action update with positive likelihood) leaves the point mass unchanged by the identical argument. Propagation pushes the atom to $F_\theta(\bar G_t,X_t,A_t,R_t)$, since integration against $\delta_{\bar G_t}$ evaluates the transition there. Induction proves $p(dG_{t+1}\mid H_{t+1})=\delta_{\bar G_{t+1}}(dG_{t+1})$. Therefore all evidence entering the persistent graph must enter via conditioning of the recurrence, including indirectly through action choices. A fully autonomous deterministic recurrence with fixed initial state cannot assimilate evidence through the graph. A deterministic transition with uncertain initial state instead transports the distribution; observation and reward likelihoods may reweight its atoms. Even a point graph can induce stochastic observation and action distributions.

\section{Controlled Likelihood, Variational Objectives and Smoothing}
\label{app:learning}
\subsection{Maximum likelihood}
For fixed controls, use the generative kernels other than the action-selection factor in Eq.~\eqref{eq:joint}. This defines a causal likelihood, not a conditional density obtained by retrospectively conditioning the observational law on all actions. Under a history-based controller, the product of its policy factors is independent of the latent trajectory at fixed observed data, so the posterior equals the normalized causal complete-data law wherever the data have positive probability. Under the first-order graph-sufficient model this yields
\begin{align}
&p_\theta(X_{1:T},R_{1:T},G_{1:T+1}\Vert A_{1:T})\nonumber\\
&=p_\theta(G_1)\prod_{t=1}^T p_\theta(X_t\mid G_t)p_\theta(R_t\mid G_t,X_t,A_t)p_\theta(G_{t+1}\mid G_t,X_t,A_t,R_t).
\end{align}
The marginal likelihood integrates over the whole trajectory. It also factorizes by the causal chain rule into $\prod_t p_\theta(X_t\mid H_t)p_\theta(R_t\mid H_t,X_t,A_t)$. The deterministic case gives
\begin{equation}
 \mathcal L_{\mathrm{WM}}=-\sum_{t=1}^T[\log p_\theta(X_t\mid\bar G_t)+\log p_\theta(R_t\mid\bar G_t,X_t,A_t)],
\end{equation}
with $\bar G_{t+1}=F_\theta(\bar G_t,X_t,A_t,R_t)$. Backpropagation through time trains the transition from subsequent losses, without direct latent labels. If reward is supplied but not modeled, treat it as an additional observed input with a latent-independent feedback mechanism, or explicitly optimize a sequential observation-only conditional objective $\sum_t\log p_\theta(X_t\mid H_t)$ without claiming a normalized joint likelihood of rewards. Externally observed informative rewards cannot be ignored while claiming exact inference for a model that includes their likelihood.

\subsection{Trajectory ELBO and causal or smoothing inference}
Let $q_\nu(G_{1:T+1}\mid H_{T+1})$ be a variational law absolutely continuous with respect to the trajectory posterior and with finite relevant expectations. The controlled complete-data density is the causal evidence times its normalized trajectory posterior (equivalently the controlled posterior at positive-probability histories). Taking the expectation of its log ratio to $q_\nu$ gives
\begin{align}
 \log p_\theta(X_{1:T},R_{1:T}\Vert A_{1:T})&=\mathcal J_{\mathrm{ELBO}}+\KL(q_\nu(G_{1:T+1}\mid H_{T+1})\Vert p_\theta(G_{1:T+1}\mid H_{T+1})),\\
 \mathcal J_{\mathrm{ELBO}}&=\E_{q_\nu}\left[\log\frac{p_\theta(X_{1:T},R_{1:T},G_{1:T+1}\Vert A_{1:T})}{q_\nu(G_{1:T+1}\mid H_{T+1})}\right].
\end{align}
Nonnegativity of KL gives the bound. Equivalently Jensen gives the bound on the logarithm of the expectation of the target/proposal ratio when the proposal covers the target (otherwise the integral over proposal support is at most the evidence).
The unrestricted smoothing factorization is
\begin{equation}
 q_\nu(G_{1:T+1}\mid H_{T+1})=q_\nu(G_1\mid H_{T+1})\prod_{t=1}^Tq_\nu(G_{t+1}\mid G_{1:t},H_{T+1}).
\end{equation}
Substitute both joint factorizations into the log ratio and separate the log terms. Applying the tower property to each transition ratio yields
\begin{align}
 \mathcal J_{\mathrm{ELBO}}&=\sum_{t=1}^T\E_{q_\nu}[\log p_\theta(X_t\mid G_t)+\log p_\theta(R_t\mid G_t,X_t,A_t)]\nonumber\\
 &\quad-\KL(q_\nu(G_1\mid H_{T+1})\Vert p_\theta(G_1))\nonumber\\
 &\quad-\sum_{t=1}^T\E_{q_\nu(G_{1:t}\mid H_{T+1})}\left[\KL\left(q_\nu(G_{t+1}\mid G_{1:t},H_{T+1})\Vert p_\theta(G_{t+1}\mid G_t,X_t,A_t,R_t)\right)\right].
\end{align}
The same expansion holds for unrestricted generative factors by reinstating their conditioning sets. A causal observation-informed trajectory family replaces the factors by
\begin{align}
 q_\nu(G_{1:T+1}\mid H_{T+1})&=q_\nu(G_1\mid X_1)\prod_{t=1}^{T-1}q_\nu(G_{t+1}\mid G_{1:t},H_{t+1},X_{t+1})\nonumber\\
 &\qquad\times q_\nu(G_{T+1}\mid G_{1:T},H_{T+1}).
\end{align}
Here $X_{t+1}$ is available for inference into $G_{t+1}$ before that event's decision, but is not available to its generative transition. The terminal factor has no later data in the episode; choosing it equal to the generative transition sets its conditional KL to zero. A smoothing family may instead exploit future observations at training time while retaining causal inference at deployment.

\subsection{Filtering variational objective}
With the unbiased positive estimator proved in Appendix~\ref{app:smc}, Jensen gives
\begin{align}
 \log p_\theta(X_{1:T},R_{1:T}\Vert A_{1:T})&=\log\E_{\mathrm{SMC}}[\widehat{\mathcal E}_T]\ge\E_{\mathrm{SMC}}[\log\widehat{\mathcal E}_T]\\
 &=\E_{\mathrm{SMC}}\left[\sum_{t=1}^T(\log\widehat c_t^X+\log\widehat c_t^R)\right]=\mathcal J_{\mathrm{FIVO}}.\nonumber
\end{align}
For a single particle with no resampling this is the ELBO of its trajectory proposal, including the initial prior/proposal ratio and, if sampled, a terminal graph drawn from its generative transition. Unbiased evidence does not imply unbiased log-evidence or gradient. In particular, resampling probabilities depend on model parameters; simply differentiating a realized computation while detaching discrete resampling generally does not recover the full derivative of the expected objective. Larger particle counts alone do not establish consistency of a particular gradient estimator.

\subsection{Fisher's identity}
Under regularity permitting differentiation under the integral and positive evidence, write the complete-data density as $p_\theta(X_{1:T},R_{1:T},G_{1:T+1}\Vert A_{1:T})$. Then
\begin{align}
 \nabla_\theta\log p_\theta(X_{1:T},R_{1:T}\Vert A_{1:T})
 &=\frac{\int \nabla_\theta p_\theta(X_{1:T},R_{1:T},g_{1:T+1}\Vert A_{1:T})dg_{1:T+1}}{p_\theta(X_{1:T},R_{1:T}\Vert A_{1:T})}\\
 &=\int p_\theta(g_{1:T+1}\mid H_{T+1})\nabla_\theta\log p_\theta(X_{1:T},R_{1:T},g_{1:T+1}\Vert A_{1:T})dg_{1:T+1}.\nonumber
\end{align}
Expanding the score gives the prior score plus the sum of observation, reward and transition scores. This expression uses the smoothing posterior and connects to EM and particle smoothing. Approximate smoothers provide approximate gradients, not generally unbiased exact gradients. A deterministic model with parameter-dependent point-mass support need not satisfy the regularity of this density-based identity; use differentiation through the deterministic recurrence instead.

\section{Joint Policies and Cooperative Learning: Derivations}
\label{app:policy}
\label{app:proofs}
\subsection{Marginal dependence and shared-particle sampling}
At fixed $H_t,X_t$, let $f_i(a_t^i),f_j(a_t^j)$ be square-integrable, $i\ne j$. In this subsection expectations involving $G_t$ refer to the mixture component drawn from the graph belief, not the hidden state in the controlled joint law. Conditional on this component, write the means as $\mu_i(G_t),\mu_j(G_t)$. The tower property gives
\begin{align}
\E[f_i f_j\mid H_t,X_t]&=\E_{G_t\mid H_t,X_t}[\E[f_i f_j\mid G_t,H_t,X_t]],\\
\E[f_i\mid H_t,X_t]&=\E_{G_t\mid H_t,X_t}[\mu_i(G_t)].
\end{align}
Subtracting the product of the conditional means gives the law of total covariance:
\begin{align}
\operatorname{Cov}(f_i,f_j\mid H_t,X_t)&=\E_{G_t\mid H_t,X_t}[\operatorname{Cov}(f_i,f_j\mid G_t,H_t,X_t)]\nonumber\\
&\quad+\operatorname{Cov}_{G_t\mid H_t,X_t}(\mu_i(G_t),\mu_j(G_t)).
\end{align}
The first term vanishes for conditionally independent actions. The second need not vanish, but uncertainty alone does not ensure nonzero covariance. For example, let a shared binary graph hypothesis have probability $1/2$ for either value and two conditionally independent agents choose the corresponding binary action with probability $0.9$. The joint probabilities for $(0,0),(0,1),(1,0),(1,1)$ are $(0.41,0.09,0.09,0.41)$; the marginals are uniform and mutual information is $2(0.41)\log(0.41/0.25)+2(0.09)\log(0.09/0.25)>0$. If the graph is deterministic at fixed history, the second covariance term vanishes, but the first need not for autoregressive policies.

For a particle belief, shared index $k^*\sim\operatorname{Cat}(w_t^{X,(1:K)})$ followed by $A_t\sim\Pi_\psi(\cdot\mid G_t^{(k^*)},H_t,X_t)$ has marginal probability $\sum_k w_t^{X,(k)}\Pi_\psi(A_t\mid G_t^{(k)},H_t,X_t)$ by total probability. Independent graph draws for agents instead give $\prod_i\sum_k w_t^{X,(k)}\pi_{\psi_i}(a_t^i\mid G_t^{(k)},H_t,X_t)$ for conditionally independent component policies, which is generally a different law. The unrestricted model uses the same argument with $G_{1:t}$ in place of $G_t$.

\subsection{Behavior cloning}
At each demonstrated history use the controlled filter to form a belief, then score the expert action under the deployed joint policy:
\begin{equation}
\mathcal L_{\mathrm{BC}}=-\sum_t\log\left[\sum_k w_t^{X,(k)}\prod_i\pi_{\psi_i}(a_t^i\mid G_t^{(k)},H_t,X_t,a_t^{<i})\right].
\end{equation}
For independent policies omit $a_t^{<i}$. A sum of individual marginal log likelihoods is not generally the joint likelihood. Demonstrations with privileged latent information may instead be treated as informative actions in a separately specified observational world model. For the deployed-policy imitation objective, the belief is the one available to the learner before its action. Optimizing the world model jointly with the policy requires differentiating through that inference mechanism; frozen-world-model imitation does not train graph communication directly.

\subsection{Likelihood-ratio policy gradient}
Define $u(R_t)=r_t^0+\sum_i\lambda_i r_t^i$, $U(\tau)=\sum_t\gamma^{t-1}u(R_t)$ and $\tau=(X_{1:T},A_{1:T},R_{1:T})$. Assume environment conditional laws do not depend directly on $\psi$, and the deployed policy uses only available history. Then
\begin{equation}
 p_\psi(\tau)=\prod_t p_{\mathrm{env}}(X_t\mid H_t)\overline\Pi_\psi(A_t\mid H_t,X_t)p_{\mathrm{env}}(R_t\mid H_t,X_t,A_t).
\end{equation}
Here $p_{\mathrm{env}}$ integrates any hidden environment state and is defined under controls. For $J(\psi)=\int p_\psi(\tau)U(\tau)d\tau$, differentiating under the integral gives
\begin{align}
\nabla_\psi J&=\int U(\tau)\nabla_\psi p_\psi(\tau)d\tau\\
&=\E_{p_\psi}[U(\tau)\nabla_\psi\log p_\psi(\tau)]\\
&=\E_{p_\psi}\left[U(\tau)\sum_{t=1}^T\nabla_\psi\log\overline\Pi_\psi(A_t\mid H_t,X_t)\right].
\end{align}
At fixed available history $C_t=(H_t,X_t)$, and under regularity allowing differentiation under the integral with parameter-independent support, the conditional score has mean zero:
\begin{align}
\E[\nabla_\psi\log\overline\Pi_\psi(A_t\mid C_t)\mid C_t]
&=\int\overline\Pi_\psi(a\mid C_t)\frac{\nabla_\psi\overline\Pi_\psi(a\mid C_t)}{\overline\Pi_\psi(a\mid C_t)}da\nonumber\\
&=\nabla_\psi\int\overline\Pi_\psi(a\mid C_t)da=\nabla_\psi 1=0.
\end{align}
For discrete actions the integral is a sum. A score is not itself zero; its conditional mean is. By the tower property, any pre-action measurable multiplier (including past rewards or an action-independent baseline) has zero expected product with the score. With $U_t=\sum_{s=t}^T\gamma^{s-t}u(R_s)$ and baseline $V_t$ (e.g., a learned $V_\eta(H_t,X_t)$),
\begin{equation}
 \nabla_\psi J=\E_{p_\psi}\left[\sum_{t=1}^T\gamma^{t-1}(U_t-V_t)\nabla_\psi\log\overline\Pi_\psi(A_t\mid H_t,X_t)\right].
\end{equation}
For a finite-particle implementation, augment the trajectory by its internal inference draws. If inference kernels do not depend directly on $\psi$ at fixed realized history and internal state, and internal randomness is independent of environmental randomness given the information used to generate it, only the action kernels contribute to the trajectory score. The same proof then uses the pre-action information including the internal particle state, retaining its randomness in the trajectory expectation. One uses the actual collection-time mixture score and a baseline independent of the sampled action conditional on that state. This is exact for the implemented finite-particle policy under these assumptions, not necessarily for the ideal exact-belief policy. If inference depends directly on $\psi$, its contribution must also be included; dependence through the realized action history alone does not add a score term at fixed history.

\subsection{Mixture policy score}
With a frozen world model and a fixed history, differentiate Eq.~\eqref{eq:mixpolicy}:
\begin{align}
 \nabla_\psi\log\overline\Pi_\psi(A_t\mid H_t,X_t)&=\frac{\int p_\theta(g\mid H_t,X_t)\nabla_\psi\Pi_\psi(A_t\mid g,H_t,X_t)dg}{\overline\Pi_\psi(A_t\mid H_t,X_t)}\\
 &=\int \chi_\psi(g\mid H_t,X_t,A_t)\nabla_\psi\log\Pi_\psi(A_t\mid g,H_t,X_t)dg,
\end{align}
where $\chi_\psi(g\mid H_t,X_t,A_t)=p_\theta(g\mid H_t,X_t)\Pi_\psi(A_t\mid g,H_t,X_t)/\overline\Pi_\psi(A_t\mid H_t,X_t)$. This responsibility is the conditional distribution of the \emph{internal sampled graph component} given the action, not a correction to the environmental graph belief. For a weighted particle belief, integration reduces to a sum and
\begin{align}
 \chi_t^{(k)}&=\frac{w_t^{X,(k)}\Pi_\psi(A_t\mid G_t^{(k)},H_t,X_t)}{\sum_j w_t^{X,(j)}\Pi_\psi(A_t\mid G_t^{(j)},H_t,X_t)},\\
 \nabla_\psi\log\overline\Pi_\psi(A_t\mid H_t,X_t)&=\sum_k\chi_t^{(k)}\sum_i\nabla_\psi\log\pi_{\psi_i}(a_t^i\mid G_t^{(k)},H_t,X_t,a_t^{<i}).
\end{align}
The second equality follows by differentiating the logarithm of the autoregressive product; independent policies omit the preceding action sequence. Substitution in the likelihood-ratio gradient yields
\begin{equation}
 \nabla_\psi J=\E\left[\sum_t\gamma^{t-1}(U_t-V_t)\sum_k\chi_t^{(k)}\sum_i\nabla_\psi\log\pi_{\psi_i}(a_t^i\mid G_t^{(k)},H_t,X_t,a_t^{<i})\right].
\end{equation}
The expression assumes a frozen belief at a fixed history. If the normalized weights also depend differentiably on $\psi$ at fixed particle locations, an additional $\sum_k\chi_t^{(k)}\nabla_\psi\log w_t^{X,(k)}$ appears; parameter-dependent particle locations and sampling mechanisms require their own derivatives. No independence of agent actions after belief marginalization is assumed.

\subsection{Joint optimization and sampled-component gradients}
\label{app:jointlearning}
Let $\vartheta=(\theta,\psi,\nu)$, with disjoint parameter sets for exposition. Equation~\eqref{eq:jointlearning} allows world-model pretraining, frozen-world-model imitation/control, and joint optimization. In deterministic HIVE write $\bar G_{t+1}=F_\theta(\bar G_t,X_t,A_t,R_t)$, including the encoders in $\theta$. At fixed observed history the derivative satisfies
\begin{equation}
 \frac{d\bar G_{t+1}}{d\theta}=\partial_\theta F_\theta+\partial_{G_t}F_\theta\frac{d\bar G_t}{d\theta}.
\end{equation}
For differentiable continuous node states (e.g., fixed connectivity), this recursion supplies the BPTT derivative of $\log\Pi_\psi(A_t\mid\bar G_t,H_t,X_t)$ through the policy readout, transition and interaction encoders. In imitation the demonstrated actions are held fixed. In RL the action likelihood-ratio gradient multiplies the total derivative of the log policy at fixed realized history; it does not differentiate through sampled discrete actions or external environment outcomes.

For particles with positive weights, define $P_k=\Pi_\psi(A_t\mid G_t^{(k)},H_t,X_t)$ and $w_k=w_t^{X,(k)}$. Conditional on the internal base randomness and realized discrete ancestry, differentiating the mixture gives
\begin{align}
 \frac{d}{d\vartheta}\log\sum_k w_k P_k
 &=\frac{\sum_k (P_k\,d w_k/d\vartheta+w_k\,d P_k/d\vartheta)}{\sum_jw_jP_j}\\
 &=\sum_k\chi_t^{(k)}\left(\frac{d\log w_k}{d\vartheta}+\frac{d\log P_k}{d\vartheta}\right),\\
 \frac{d\log P_k}{d\vartheta}&=\partial_\vartheta\log P_k+\partial_{G_t^{(k)}}\log P_k\frac{dG_t^{(k)}}{d\vartheta}.
\end{align}
The last term is available for reparameterizable graph coordinates; the first includes direct policy-parameter effects. The weight term includes likelihood and proposal corrections and their normalization. The same score differentiates the imitation loss (with a minus sign) or enters the likelihood-ratio RL objective. If inference uses parameter-dependent discrete samples (including resampling indices), conditional path derivatives alone are insufficient for an exact gradient. For a discrete inference trace $B$ with conditional sampling law $P_\vartheta(B)$ and integrable downstream objective $f_\vartheta(B)$, at fixed exogenous inputs,
\begin{equation}
 \nabla_\vartheta\E_B[f_\vartheta(B)]=\E_B[\nabla_\vartheta f_\vartheta(B)+f_\vartheta(B)\nabla_\vartheta\log P_\vartheta(B)].
\end{equation}
In interactive RL the corresponding trace score terms enter the trajectory likelihood-ratio estimator with downstream returns; for a general random computation graph one conditions on each draw's available history. Continuous reparameterized draws use path derivatives instead. Detaching discrete resampling scores is an approximation, not an exact gradient claim. The displayed derivatives assume differentiability and parameter-independent support where scores are used; discrete graph connectivity requires appropriate discrete inference/gradient methods. Joint training is a supported objective, not an experimentally established result here.

With a frozen world model and policy-independent inference, an alternative RL estimator samples the shared component $k^*\sim\operatorname{Cat}(w_t^X)$ then the joint action from $P_{k^*}$. Its augmented action score is $\nabla_\psi\log P_{k^*}$, because $\nabla_\psi\log w_{k^*}=0$. Conditional on the realized action and particle state, the index has law $\chi_t^{(k)}$, hence
\begin{equation}
 \E[\nabla_\psi\log P_{k^*}\mid A_t,H_t,X_t,\{G_t^{(k)},w_k\}_{k=1}^K]
 =\sum_k\chi_t^{(k)}\nabla_\psi\log P_k.
\end{equation}
If the index is used only to generate the action and has no separate effect on the environment or subsequent inference, conditioning on the action makes future return independent of that index. The sampled-component score then gives an unbiased alternative to the mixture-score policy gradient for the implemented policy, using only the sampled component's policy factors. The mixture score Rao--Blackwellizes this index randomness. This does not replace the joint-mixture likelihood in behavior cloning, and does not remove the cost of observation filtering.

\section{Architectural Parameterizations and Directed Information Flow}
\label{app:architecture}
\label{app:isolation}
\subsection{Example transition and adaptation families}
Equation~\eqref{eq:graphlayer} allows arbitrary learned node-update functions. For example, with binary connectivity, define $\beta_{mn,t}^{(\ell)}$ by a learned attention score $s_{mn,t}^{(\ell)}$ computed from the endpoint node representations after the input assimilation in Eq.~\eqref{eq:graphinput}, normalized over incoming neighbors:
\begin{align}
 \beta_{mn,t}^{(\ell)}&=\frac{\exp s_{mn,t}^{(\ell)}}{\sum_{u\in\mathcal N_W(n)}\exp s_{un,t}^{(\ell)}},\qquad m\in\mathcal N_W(n),\\
 m_{n,t}^{(\ell)}&=\sum_{m\in\mathcal N_W(n)}\beta_{mn,t}^{(\ell)}\Phi^{(\ell)}(z_{m,t}^{(\ell)}),\\
 z_{n,t}^{(\ell+1)}&=F_{\mathrm{upd},n}^{(\ell)}(z_{n,t}^{(\ell)},m_{n,t}^{(\ell)}).
\end{align}
For an empty neighborhood take the aggregated message to be zero. Softmax learns relative strengths on allowed edges but assigns weight one to a sole incoming neighbor. To learn independent attenuation or suppression even in this case, a suitable alternative is
\begin{equation}
 \beta_{mn,t}^{(\ell)}=\operatorname{sigmoid}(s_{mn,t}^{(\ell)}),\qquad m\in\mathcal N_W(n),
\end{equation}
with the same message sum, or normalized attention including a self-loop. The independent gates need not sum to one. Binary connectivity masks forbidden edges; learned gates modulate permitted communication pathways. For an explicitly weighted graph, one alternative is to replace the attention coefficients by $W_{mn}$ in the sum, with any desired normalization specified by the architecture. The graph update need not use either construction.

In a route-local variant, replace $h_t$ in node $n$'s input assimilation $F_{\mathrm{in},n}$ by $\{h_t^i:i\in\mathcal R_n\}$; scores on an edge may also use its endpoint representations. Here $\mathcal R_n$ is an optional input-access restriction rather than a required component of HIVE. For example, if an agent reads several nodes, those nodes may each receive that agent's interaction encoding. A reciprocal access specialization sets $\mathcal R_n=\{i:n\in\mathcal S_i^{\mathrm{obs}}\cup\mathcal S_i^{\mathrm{pol}}\}$. Neither reciprocity nor one-to-one association is required. This is distinct from the learned routing case where all nodes can inspect all encodings. The isolation result below applies only when information access is restricted accordingly, and when no global distribution head or other operation bypasses those restrictions.

In the fixed-connectivity setting, a graph network can parameterize per-node Gaussian means and scales $\mu_{n,t+1},\sigma_{n,t+1}$ from the final message-passing representations. One possible kernel is
\begin{equation}
 p(Z_{t+1}\mid Z_t,X_t,A_t,R_t)=\prod_{n=1}^M\mathcal N(z_{n,t+1};\mu_{n,t+1},\operatorname{diag}(\sigma_{n,t+1}^2)).
\end{equation}
Reparameterization uses $z_{n,t+1}=\mu_{n,t+1}+\sigma_{n,t+1}\odot\epsilon_{n,t+1}$ with independent standard Gaussian noise. Conditional independence of innovations does not preclude dependence through current nodes. Correlated joint heads, mixture kernels and deterministic heads are alternatives. The model architecture is not tied to this Gaussian choice.

For pathway $b\in\{\mathrm{obs},\mathrm{pol}\}$, let $\mathcal S_i^b$ be the graph node subset read by the network $D_i^b$. Its output can generate adaptations at multiple layers or sites. A state-gated low-rank update at site $s$ is, for instance,
\begin{equation}
 \Delta W_{i,s,t}^{b}=\frac{\kappa}{r}U_{i,s}^{b}\operatorname{diag}\big[\tanh(Q_{i,s}^{b}d_{i,t}^{b}+c_{i,s}^{b})\big]V_{i,s}^{b},\qquad d_{i,t}^{b}=D_{i,\mathrm{read}}^b(\{z_{n,t}:n\in\mathcal S_i^b\}),
\end{equation}
where $r$ is rank, $\kappa$ is a scaling constant and the factors and gate map are learned. This is an illustrative SALM write interface, not a universal requirement. For token sequence $a_t^i=(a_{t,1}^i,\ldots,a_{t,m_i}^i)$, including termination, the adapted policy is the product of its token probabilities conditional on the visible context, earlier tokens and the generated adaptation. Observation likelihoods are defined analogously. A structured action type and payload can instead be modeled by separate normalized heads.

\subsection{Graph-mediated information transfer versus centralized inference}
\begin{proposition}[Route-local structural isolation]
\label{thm:isolation}
Consider a fixed graph, route-local encoding, $L$ synchronous edge-local message-passing rounds per event, and node-local transition heads. Hold the initial state, transition randomness, actions, reward inputs and all other observed streams fixed, except for an intervention on agent $j$'s observation at event $s<t$. Assume the intervention affects only input routes of agent $j$, and that all non-graph inputs to agent $i$'s policy (including visible history and earlier same-round actions, if used) are unchanged. If no directed walk of length at most $(t-s)L$ connects any node receiving that intervention to any node read by agent $i$'s policy, then agent $i$'s graph-conditioned policy at event $t$ is invariant to the intervention.
\end{proposition}
\begin{proof}
By Eq.~\eqref{eq:graphinput}, before message passing only nodes on the intervention's input routes can change. By induction over message-passing rounds, one round can extend the set of affected nodes only by one directed edge; local heads and retained states cannot extend it beyond that set. Iterating over $t-s$ updates yields the stated reachability bound. With no affected readout node, the graph-to-adaptation output for agent $i$ is unchanged. Holding its non-graph policy inputs fixed then leaves its conditional policy unchanged. Where differentiable, the corresponding cross-agent Jacobian is zero.
\end{proof}
The qualification on other streams matters: actions, rewards, explicit text and global operations can provide additional paths. Even if individual graph particles satisfy this proposition, centralized Bayesian likelihood reweighting can create another route. If changing agent $j$'s evidence changes the shared weights from $w_k$ to $w_k'$, the marginal policy difference with fixed particle-specific readouts is $\sum_k(w_k'-w_k)\pi_i(\cdot\mid G_t^{(k)},H_t,X_t)$, which need not vanish. Hence edge removal isolates the message-passing pathway only when routing, visible inputs, shared weights and other channels are controlled. This distinction is central to designing causal communication ablations.

\subsection{Hierarchies and heterogeneous computation}
With a bidirectional star, a coordinator node connects to each worker and no workers connect directly. Two rounds allow a directed path between workers. A directed hierarchy may include edges from each higher-level node to any lower-level node (not just its children), with reverse edges optional. Separate input and readout routes determine which models contribute and which models receive adaptations; graph nodes need not be in one-to-one correspondence with models. A large LLM may have no external action other than a fixed null symbol but contribute encoded internal computation to the graph. If only leaf agents act, the joint policy contains their nontrivial action factors and degenerate null factors for the others. A purely downward graph cannot transmit worker evidence upward unless separate input routing or other channels provide it. Whether heterogeneous graphs learn useful roles, improve task performance or reduce inference cost is an empirical question.

\section{Preliminary Pretrained-Language-Model Diagnostics}
\label{app:experiments}
These controlled in-sample experiments use the earlier fixed-connectivity, deterministic active recursive HIVE variant without a reward model. They are diagnostic rather than held-out benchmarks, and do not establish superiority over language communication or the performance of the reward-conditioned model proposed here. Fifteen training configurations and one unexecuted joint-training configuration are summarized below. Evaluation of the broader architecture is ongoing.

\subsection{Two-agent architecture and training protocol}
\label{app:exp_hive_setup}
Both agents share a frozen Qwen2.5-0.5B-Instruct backbone~\citep{qwen2024qwen25} (24 layers, hidden width 896, 494,032,768 parameters). The graph contains two eight-dimensional nodes, starts at zero, and is either bidirectionally connected with unit edge weights or disconnected. Agent $i$ routes its own event encoding to node $i$ and reads only node $i$. There is no global node or shared text in local-context conditions. Final-layer contextual embeddings are separately pooled for observations and actions, normalized and projected to 32 dimensions. The graph uses a GRU~\citep{cho2014gru} message-passing update of width 32 with one or two synchronous rounds and a deterministic eight-dimensional output head. This is a particular earlier instantiation of the architecture, not a restriction of the general formulation or a test of the input-assimilation timing in Eq.~\eqref{eq:graphinput}. New comparisons should state which injection convention and training regime they use.

Observation and policy adaptation pathways are separate but their respective parameters are shared across agents. The two interfaces are gated LoRA (rank 8, scaling 16) and four soft-prompt tokens. The joint emission and policy factorize across agents given the graph and local context. Policy-only training uses AdamW~\citep{loshchilov2019adamw} (learning rate $2\times 10^{-3}$, gradient clipping 1, batch size 16, early stop below 0.01 nats); graph encoding and dynamics remain frozen, so this arm tests graph-mediated transfer through a fixed random reservoir, not learned communication. World-model-only training updates graph encoders, transitions and emission adaptations with policies frozen. The shared-text oracle sees the full transcript, unlike the local arms. Frozen backbone invariance was checked in the completed runs. All results are in-sample unless explicitly identified otherwise.

\begin{table}[htbp]
\centering
\small
\caption{Parameter counts for the two-agent pilot. Policy-only training optimized 544,128 gated-LoRA or 463,488 soft-prompt parameters. The world-model-only gated-LoRA arm optimized 726,472 parameters including encoders, transition and emission adaptation.}
\label{tab:hive_params}
\begin{tabular}{lrrr}
\toprule
Component & Gated LoRA ($r{=}8, \alpha{=}16$) & Soft Prompt ($m{=}4$) & Frozen Backbone \\
\midrule
Observation event encoder & 86,176 & 86,176 & -- \\
Action event encoder & 86,176 & 86,176 & -- \\
Transition input proj + head & 2,600 & 2,600 & -- \\
GRU message passing (hidden 32) & 7,392 & 7,392 & -- \\
Graph prior + node readouts & 0 & 0 & -- \\
Shared emission adapter & 544,128 & 463,488 & -- \\
Shared policy adapter & 544,128 & 463,488 & -- \\
\midrule
\textbf{Total HIVE module params} & \textbf{1,270,600} & \textbf{1,109,320} & \textbf{0} (494,032,768 total) \\
\bottomrule
\end{tabular}
\end{table}

\begin{figure}[htbp]
\centering
\includegraphics[width=0.92\textwidth]{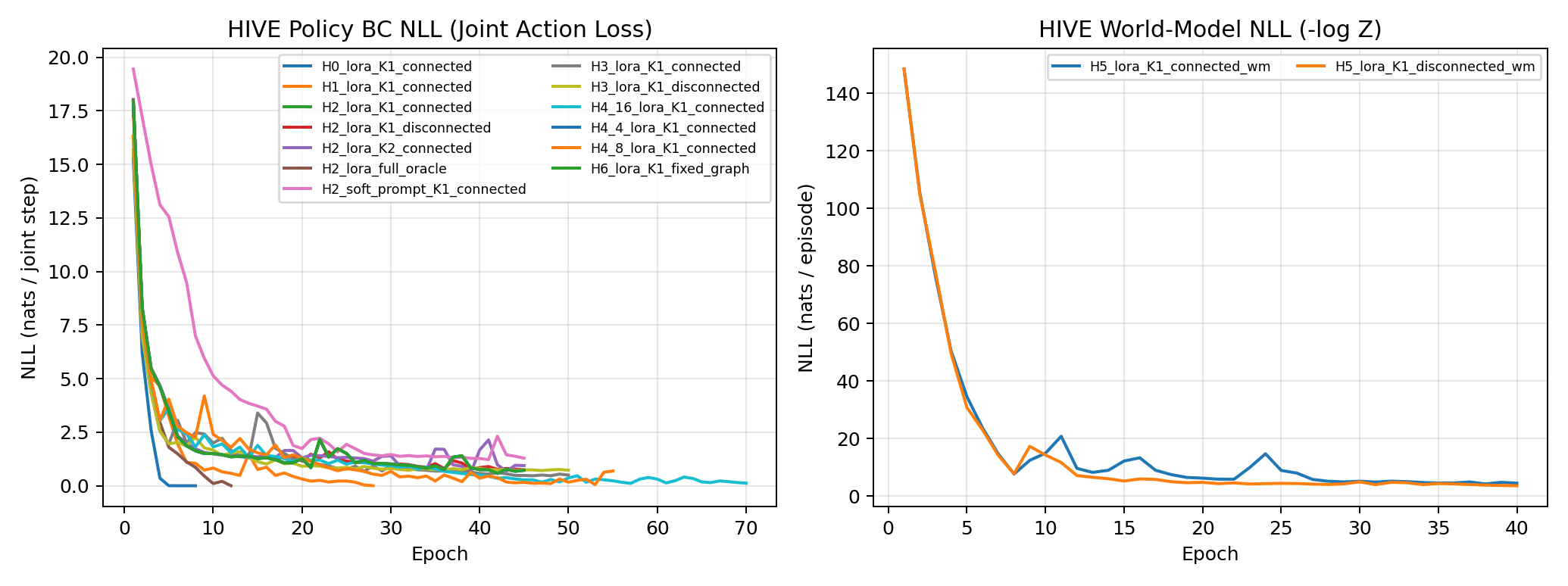}
\caption{HIVE behavior-cloning and world-model training NLL learning curves across experiments \texttt{H0}--\texttt{H6} on frozen Qwen2.5-0.5B-Instruct. The original plot labels K1 and K2 are historical run identifiers for $L=1$ and $L=2$ message-passing rounds, respectively; throughout the mathematical formulation $K$ counts particles (here $K=1$).}
\label{fig:hive_curves}
\end{figure}

\begin{figure}[htbp]
\centering
\includegraphics[width=0.92\textwidth]{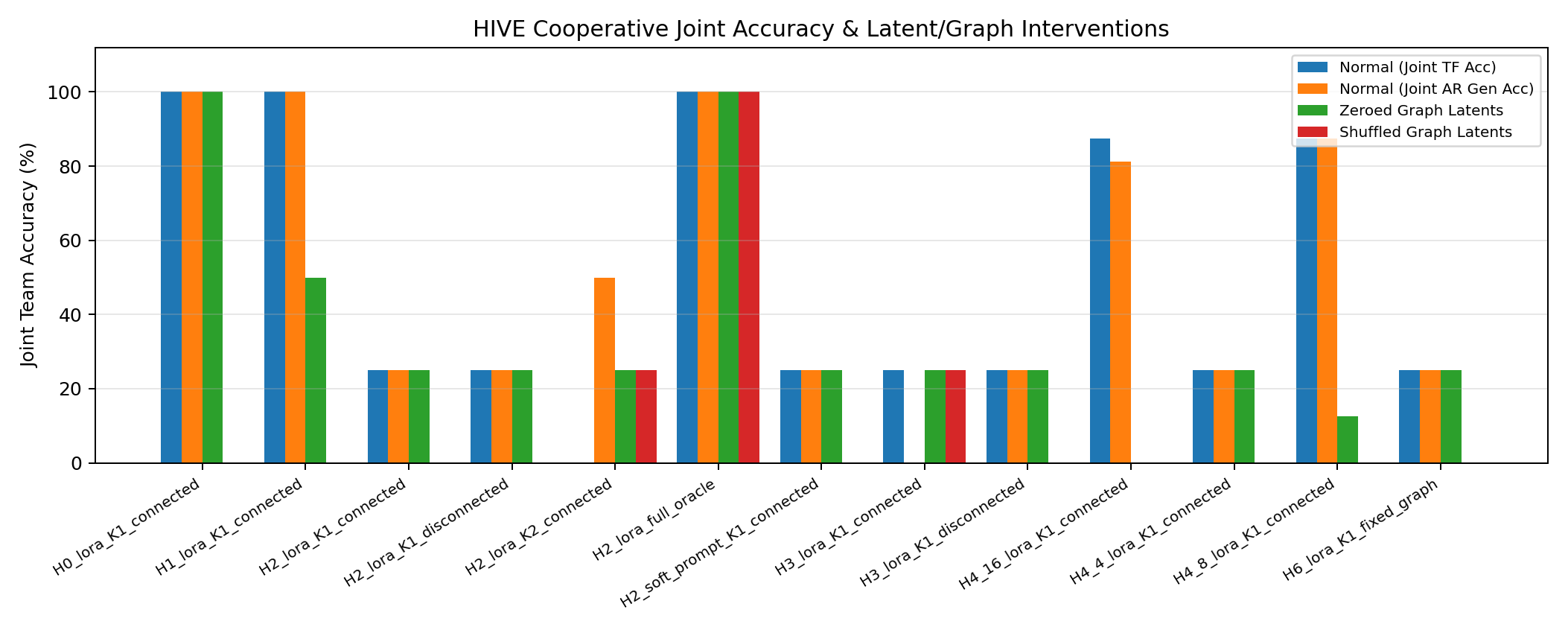}
\caption{HIVE joint team accuracy under normal teacher-forced evaluation, greedy autoregressive generation, zeroed graph latents, and episode-shuffled graph latents.}
\label{fig:hive_interventions}
\end{figure}

\begin{figure}[htbp]
\centering
\includegraphics[width=0.92\textwidth]{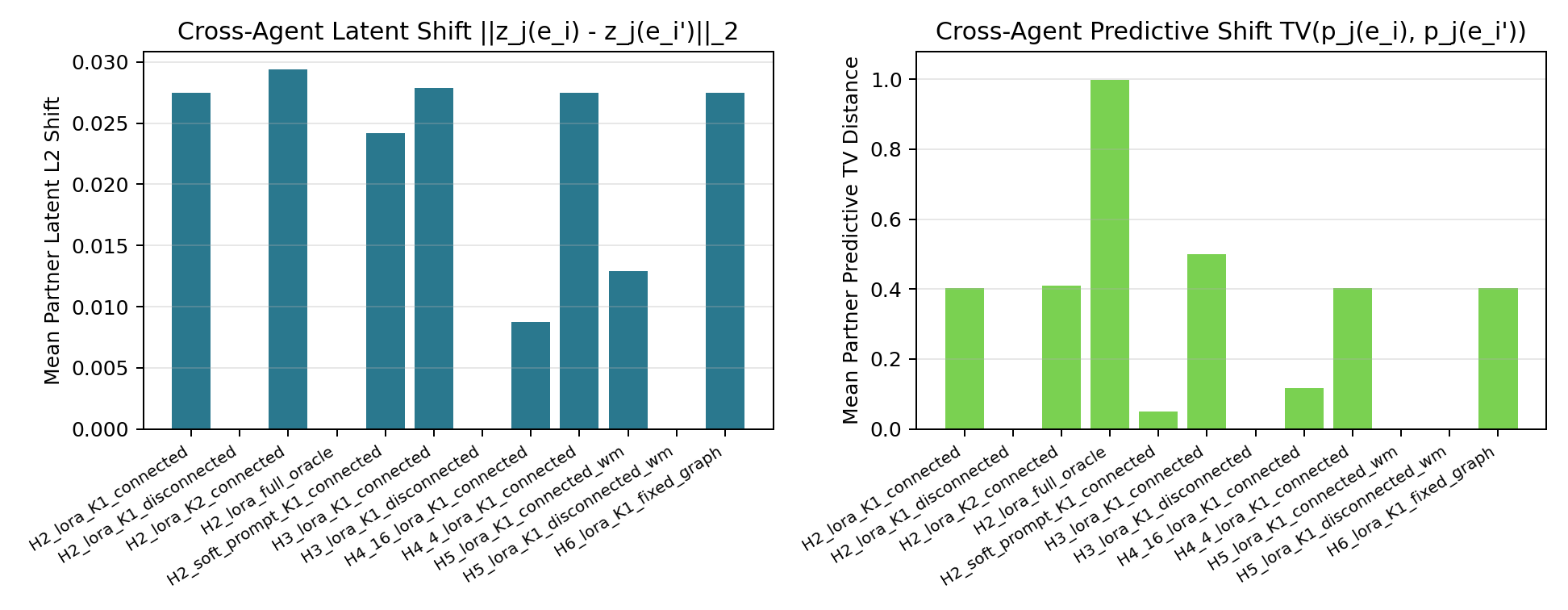}
\caption{Cross-agent counterfactual evidence sensitivity: partner latent $\ell_2$ shift ($\Delta z$) and partner predictive total-variation shift ($\Delta\mathrm{TV}$) when altering only the other agent's private evidence. Original K1/K2 run labels refer to $L=1/2$ message-passing rounds, not particle counts. Disconnected graphs ($W=0$) produce identically zero shift ($< 10^{-6}$).}
\label{fig:hive_transfer}
\end{figure}

\paragraph{Master summary and diagnostic figures.}
Table~\ref{tab:hive_master} reports the pilot configurations and outcomes, and Figures~\ref{fig:hive_curves}--\ref{fig:hive_transfer} visualize learning curves, latent interventions, and counterfactual cross-agent partner influence.

\begin{table}[htbp]
\centering
\scriptsize
\setlength{\tabcolsep}{2.4pt}
\caption{Summary of all 16 HIVE deterministic diagnostic configurations on frozen \texttt{Qwen/Qwen2.5-0.5B-Instruct} (all completed runs verified 0 trainable backbone parameters and bit-exact invariance). \textbf{Joint TF / AR}: both agents simultaneously correct; \textbf{A1 / A2}: per-agent TF accuracy; \textbf{Zero / Shuf}: joint TF accuracy under zeroed or episode-shuffled graph states; $\Delta z$, $\Delta\mathrm{TV}$: mean counterfactual partner latent $\ell_2$ shift and predictive total-variation shift when changing only the partner's private clue. Parentheses in run labels indicate message-passing rounds $L$; all runs use one graph particle.}
\label{tab:hive_master}
\begin{tabular}{lrrrrrrrrrrrr}
\toprule
Run & Episodes & Epochs & WM NLL & Pol NLL & Joint TF & A1/A2 & Joint AR & Zero & Shuf & $\Delta z$ & $\Delta\mathrm{TV}$ & Time(s) \\
\midrule
H0 LoRA connected (1) & 1 & 8/25 & 73.201 & 0.0000 & 100.0\% & 100/100 & 100.0\% & 100.0\% & -- & -- & -- & 208.6 \\
H1 LoRA connected (1) & 2 & 28/35 & 73.388 & 0.0043 & 100.0\% & 100/100 & 100.0\% & 50.0\% & 0.0\% & -- & -- & 590.0 \\
H2 LoRA connected (1) & 4 & 45/45 & 73.389 & 1.2986 & 25.0\% & 75/50 & 25.0\% & 25.0\% & 0.0\% & 0.0275 & 0.4025 & 1380.8 \\
H2 LoRA disconnected (1) & 4 & 45/45 & 73.387 & 1.4741 & 25.0\% & 50/50 & 25.0\% & 25.0\% & 0.0\% & 0.0000 & 0.0000 & 1683.9 \\
H2 LoRA connected (2) & 4 & 45/45 & 73.394 & 2.4796 & 0.0\% & 25/50 & 50.0\% & 25.0\% & 25.0\% & 0.0294 & 0.4096 & 1176.1 \\
H2 prompt connected (1) & 4 & 45/45 & 71.416 & 2.6605 & 25.0\% & 50/25 & 25.0\% & 25.0\% & 0.0\% & 0.0242 & 0.0496 & 1211.3 \\
H2 full-text oracle & 4 & 12/45 & 59.995 & 0.0110 & 100.0\% & 100/100 & 100.0\% & 100.0\% & 100.0\% & 0.0000 & 0.9995 & 854.4 \\
H3 LoRA connected (1) & 4 & 50/50 & 84.794 & 1.4408 & 25.0\% & 50/50 & 0.0\% & 25.0\% & 25.0\% & 0.0279 & 0.4998 & 1941.7 \\
H3 LoRA disconnected (1) & 4 & 50/50 & 84.784 & 2.1120 & 25.0\% & 25/50 & 25.0\% & 25.0\% & 0.0\% & 0.0000 & 0.0000 & 1910.8 \\
H4 4 episodes (1) & 4 & 45/45 & 73.389 & 1.2986 & 25.0\% & 75/50 & 25.0\% & 25.0\% & 0.0\% & 0.0275 & 0.4025 & 1137.2 \\
H4 8 episodes (1) & 8 & 55/55 & 86.198 & 0.7520 & 87.5\% & 88/88 & 87.5\% & 12.5\% & 0.0\% & --$^\ddagger$ & --$^\ddagger$ & 3869.3 \\
H4 16 episodes (1) & 16 & 70/70 & 86.761 & 0.3757 & 87.5\% & 94/88 & 81.2\% & 0.0\% & 0.0\% & 0.0088 & 0.1168 & 9980.3 \\
H5 connected WM (1) & 4 & 40/40 & 2.1319 & 10.515 & 100\%$^\dagger$ & 100/100 & -- & 100\%$^\dagger$ & 100\%$^\dagger$ & 0.0129 & 0.0009 & 657.9 \\
H5 disconnected WM (1) & 4 & 40/40 & 1.7830 & 10.461 & 100\%$^\dagger$ & 100/100 & -- & 100\%$^\dagger$ & 100\%$^\dagger$ & 0.0000 & 0.0000 & 648.6 \\
H6 fixed graph (1) & 4 & 45/45 & 73.389 & 1.2986 & 25.0\% & 75/50 & 25.0\% & 25.0\% & 0.0\% & 0.0275 & 0.4025 & 1070.1 \\
H7 joint training & \multicolumn{12}{l}{Not conducted; see Section~\ref{app:exp_h7}.} \\
\bottomrule
\end{tabular}

\vspace{3pt}
\footnotesize $^\dagger$ In \texttt{H5}, terminal observations contain the codeword for WM supervision and policy adapters are frozen; see Section~\ref{app:exp_h5} for WM ranking metrics. $^\ddagger$ H4 (8 episodes) contains 0 partner-matched episode pairs sharing an identical single-agent clue with differing partner clues.
\end{table}

\subsection{Interpretation of the individual configurations}
\paragraph{H0 and H1.} A single joint episode reaches perfect memorization even with zeroed graph states (H0), which is not evidence of memory. Two conflicting episodes (H1) reach 100\% joint accuracy; zeroing and shuffling the graph reduce accuracy to 50\% and 0\%, respectively.
\paragraph{H2 and H3: complementary evidence.} Four private-evidence episodes compare connected and disconnected topology, one or two message-passing rounds, and LoRA or soft-prompt adaptation. The connected one-round LoRA condition exhibits a partner-output total-variation shift of 0.4025 under counterfactual evidence, compared with zero for disconnected nodes, but both achieve only 25\% joint teacher-forced accuracy. The full-transcript oracle reaches 100\%. The three-event H3 condition shows connected partner-output TV 0.4998 versus zero disconnected; accuracy remains limited. These results establish a conditional computational pathway in the tested configurations, not superior task performance.
\paragraph{H4 and H6: capacity and fixed graph.} At eight and sixteen training episodes, the connected graph reaches 87.5\% joint teacher-forced accuracy (7/8 and 14/16). Greedy joint accuracy at sixteen episodes is 81.2\% (13/16); zeroed and shuffled graph states reduce joint teacher-forced accuracy to zero. The four-episode H4 and H6 conditions reproduce the H2 one-round connected result. Graph dynamics remained frozen in all these policy-only tests.
\subsection{World-model optimization (H5)}
\label{app:exp_h5}
The connected and disconnected world-model-only runs reduce observation NLL from 74.212 to 2.1319 and from 74.211 to 1.7830, respectively. Nonzero graph gradients were observed. Connected training gives counterfactual latent shift 0.0129 and 25\% joint terminal codeword ranking, compared with effectively zero latent shift and 0\% joint ranking disconnected. Neither exceeds 25\% joint codeword ranking after 40 epochs. The teacher-forced 100\% entries in Table~\ref{tab:hive_master} are not codeword-inference accuracy: terminal observations contain the target for world-model supervision and policies were frozen.

\subsection{Joint optimization (H7)}
\label{app:exp_h7}
Joint optimization of graph dynamics and policy was not conducted in this diagnostic suite. The proposed joint objective is given in Eq.~\eqref{eq:jointlearning} and Appendix~\ref{app:jointlearning}. Policy-only optimization used fixed graph dynamics, so it did not test end-to-end learning of graph communication. That experiment remains ongoing work. No joint-training result is claimed.

\section{Additional Preliminary Component Pilots}
\label{app:pilot_results}
These are preliminary finite-state and toy-language-model diagnostics, not new runs or results for pretrained LLM agents. They use the earlier interaction timing and are distinct from experiments on the proposed reward-conditioned recurrence. Reported uncertainty conventions are preserved.

\subsection{Finite-state inference and parameter learning}
The convergence study used eight episodes of eight steps, 12 filter seeds, and compared against exact finite-state Bayes. Values are mean $\pm$ standard error over filter seeds.
\begin{center}
\begin{tabular}{rrrr}
\toprule
Particles & Mean TV & Final-step TV & Mean absolute log-evidence error\\\midrule
8 & $0.2496\pm0.0160$ & $0.2306\pm0.0251$ & $1.1793\pm0.1218$\\
32 & $0.1139\pm0.0056$ & $0.1186\pm0.0114$ & $0.4356\pm0.0358$\\
128 & $0.0499\pm0.0026$ & $0.0499\pm0.0049$ & $0.2136\pm0.0208$\\
512 & $0.0254\pm0.0012$ & $0.0262\pm0.0026$ & $0.1121\pm0.0052$\\
2048 & $0.0130\pm0.0004$ & $0.0123\pm0.0008$ & $0.0562\pm0.0023$\\\bottomrule
\end{tabular}
\end{center}
The trend is compatible with Monte Carlo convergence, not a proof of an exact rate. With 1600 evidence estimates at $K=8$ and resampling every step, the mean estimated/true evidence ratio was $0.9820\pm0.0230$ and mean log-evidence error was $-0.7357$. A separate 256-episode, eight-step fusion test gave final posterior true-state mass $0.428$ (agent 1 only), $0.393$ (agent 2 only), $0.680$ (both); exact MAP accuracies were $0.473$, $0.453$, and $0.773$. Treating an externally supplied action as evidence rather than control shifted the exact posterior by TV $0.2508$ in the action-evidence test.

The finite parameter-learning experiment fits four emission parameters with the prior, dynamics and policy fixed, using 256 episodes of length 20 across six datasets. An identifying positive-slope convention breaks a near sign symmetry. The exact marginal-likelihood gradient agreed with central finite differences to maximum relative error $1.2\times10^{-9}$. The experiment distinguishes consistency of no-resampling importance-sampling gradients for emission parameters from asymptotic bias of the always-resampling, detached-ancestor estimator in this reference. These facts motivate the smoothing score in Appendix~\ref{app:learning} rather than a claim that all particle gradients are unbiased.

\subsection{Joint behavior cloning}
The two-agent expert chooses agent 1's action using a latent binary variable; agent 2 copies the first agent's same-round action with probability $0.9$. Training and test each contain 64 episodes of eight steps. The table reports test log-likelihood per joint step, mean $\pm$ learner-seed standard deviation; the true graph is an oracle conditioning control, not available in the deployed filter.
\begin{center}
\begin{tabular}{lrr}
\toprule
Policy & Belief conditioned & True-graph conditioned\\\midrule
Autoregressive & $-0.748\pm0.078$ & $-0.551\pm0.077$\\
Independent & $-0.943\pm0.012$ & $-0.744\pm0.008$\\\bottomrule
\end{tabular}
\end{center}
For the belief-trained autoregressive policy, the reported graph-conditioned probabilities of agent 2 choosing left given flip/stay were $0.838/0.253$, versus $0.373/0.373$ for the independent policy. Shared uncertainty can induce marginal dependence even for the latter, but cannot express this additional dependence at fixed graph and context.

\subsection{Cooperative REINFORCE on SignalGame}
The pilot uses two agents, a true frozen finite world model, $K=8$ graph particles, an independent joint policy, a frozen width-six toy LM with two-word action support, and a node readout. Three seeds ran 80 updates of 32 three-step episodes ($\gamma=0.95$, Adam $0.02$, clipping 5), with a previous-batch running mean baseline. Only policy parameters were trained. Fresh confirmation used 256 episodes per seed and policy, with no additional training. Success is the correct collective prediction per valid step, not episode completion. Values below are per-seed success rates and seed standard deviations.
\begin{center}
\begin{tabular}{lrr}
\toprule
Seed & Untrained & REINFORCE\\\midrule
0 & 0.4987 & 0.6159\\
1 & 0.5391 & 0.6341\\
2 & 0.5104 & 0.6497\\
Mean $\pm$ SD & $0.5161\pm0.0208$ & $0.6332\pm0.0169$\\\bottomrule
\end{tabular}
\end{center}
Mean collective reward per episode increased from $1.548\pm0.062$ to $1.900\pm0.051$. On a separate monitored evaluation set, the behavior-cloned policy reached success $0.545\pm0.010$ and REINFORCE $0.604\pm0.007$; budgets differ, so this is not a sample-efficiency comparison. The learned policies are asymmetric and constant-action or no-graph controls are needed before interpreting the gain as distributed graph fusion. An exact enumeration of a four-hypothesis, four-joint-action gradient check agreed with the complete score estimator to machine precision; central finite differences for a policy encoder parameter differed by $3.06\times10^{-12}$ (independent) and $4.19\times10^{-12}$ (autoregressive). These validate the numerical gradient in the tested setting, not every possible HIVE policy.

\subsection{Radar-search pilot: imitation versus task performance}
The two-agent toy-LM comparison used three training seeds and 50 held-out episodes per seed. The trained local-text HIVE graph attained held-out expert joint-step log-likelihood $-1.90$ nats, versus $-2.09$ for an untrained graph, $-2.13$ for local text only and $-2.17$ for shared text only. Shared-text HIVE scored $-1.89$. Discovery rates were respectively $0.31$, $0.25$, $0.33$, $0.25$, and $0.27$ (reported pooled uncertainty about $0.04$ each), with the scripted central Bayesian reference at $0.98$. No learned model was distinguishable from another in task performance in this pilot; graph-conditioned imitation quality did not translate into closed-loop success. This is an important negative result, not an RL benchmark or evidence of pretrained-language-model performance.

\end{document}